%% file: main_cvpr_for_arxiv.tex
\documentclass[10pt,twocolumn,letterpaper]{article}

\usepackage[pagenumbers]{cvpr} % 
\usepackage{cvpr}
\input{preamble}

\definecolor{cvprblue}{rgb}{0.21,0.49,0.74}
\usepackage[pagebackref,breaklinks,colorlinks,allcolors=cvprblue]{hyperref}

\def\confName{CVPR}
\def\confYear{2027}

\title{Efficient Filtering and Selection of Text-to-Image Diffusion Outputs with Conformal Guarantees}
\author{Yahav Cohen\\
Bar-Ilan University, Israel\\
{\ttfamily\small coheny78@biu.ac.il}
\and
Tom Tirer\\
Bar-Ilan University, Israel\\
{\tt\small tirer.tom@biu.ac.il}
}
\begin{document}
\maketitle

\begin{abstract}
Text-to-image (T2I) diffusion and flow models spend substantial computation completing generations that may subsequently be rejected based on their quality. Early quality prediction can reduce this waste, but prediction accuracy alone provides no statistical guarantees on the quality of the retained outputs. In this paper, we propose an approach for efficient filtering and seed selection with statistical guarantees. We learn to predict a final-image quality metric from an early estimate of the clean image, using a single predictor per generative model and evaluation metric that can be reused across different tasks and user-specified reliability levels. Specifically, we develop two complementary calibration procedures: (i) a learn-then-test approach for filtering generations across prompts with ``bad-among-kept'' rate control, and (ii) a conformal risk control approach for selecting seeds per prompt with guaranteed coverage of a top-scoring seed. We evaluate our approach on four different T2I models and three different quality metrics. For filtering, our approach substantially reduces the time required to obtain a large set of top-quartile images compared to conventional post-generation evaluation. For seed selection, our simple metric-prediction approach outperforms dedicated early-selection methods, while conformal calibration additionally provides statistical guarantees. Our results demonstrate that early quality prediction combined with statistical calibration enables reliable, flexible, and computationally efficient T2I generation.
\end{abstract}

\section{Introduction}
\label{sec:intro}

In recent years, diffusion models  \cite{sohl2015deep,song2019generative,ho2020denoising,song2020score,song2020denoising}---a term we use broadly to include related flow matching frameworks \cite{lipman2023flow,liu2023flow,albergo2023building}---have established themselves as the dominant generative models for images, capturing a strong image prior that can also be leveraged for editing and restoration \cite{meng2022sdedit,atrash2026instance,kawar2022denoising,garber2024image,garber2025zero}. % 
These models transform initial noise images $\{ \mathbf{x}_T \}$ into realistic samples $\{ \mathbf{x}_0 \}$ through iterative denoising.
Conditioning the models on text prompts, enables high-quality text-to-image (T2I) generation \cite{nichol2022glide,ramesh2022hierarchical,
rombach2022high,saharia2022photorealistic,podell2024sdxl,
chen2024pixart,esser2024scaling}.

Generating several images for a given prompt is a simple way to improve the quality of the final result. Different random seeds yield different initial noise images that can lead to
substantially different outputs, even when the prompt and generation settings are fixed. 
The common strategy is to complete the generation process for each seed, compute scores for the resulting images according to an evaluation metric, e.g., CLIPScore~\cite{hessel2021clipscore}, ImageReward~\cite{xu2023imagereward}, and PickScore~\cite{kirstain2023pickapic}, and keep only the best one.
The same inefficiency arises when generating images across different prompts and discarding those that fall below a quality threshold. In both settings, the system spends denoising steps on candidates it
ultimately discards.

Intermediate denoising states $\{ \mathbf{x}_t \}$ provide information about final image quality. Recent works~\cite{Guo_2026_CVPR,Huang_2026_CVPR} use internal denoiser activations or early cross-attention maps to predict final quality scores and heuristically prioritize promising seeds. However, these approaches rely on model-specific internal features and provide no statistical guarantees on the reliability of their decisions. Even accurate quality prediction does not necessarily translate into reliable decisions about which generations to continue or discard. When filtering across prompts, we want to limit the fraction of low-quality images among those we continue. When selecting within a prompt, we want to limit the probability of discarding the seed that would have produced the highest-scoring image. These two risks are distinct and require different forms of statistical control.

In this paper, 
we decouple the quality prediction from these decisions.
We propose a simple and general approach to early quality prediction, which does not require access to internal denoiser features. And importantly, we develop complementary calibration procedures that leverage these predictions for efficient image filtering and seed selection with finite-sample statistical guarantees on the corresponding risks using conformal inference and related techniques \citep{vovk2005algorithmic,geifman2017selective,angelopoulos2021gentle,angelopoulos2024conformal,angelopoulos2025learn}.

Specifically, 
we leverage the fact that already at an early diffusion state, $\mathbf{x}_t$, an estimate of the final clean image $\hat{\mathbf{x}}_0(\mathbf{x}_t)$ can be constructed using the model. 
For each generator configuration and quality metric, we train one lightweight metric predictor using the text-prompt, $\hat{\mathbf{x}}_0(\mathbf{x}_{t_0})$ at early $t_0$, and its metric score. 
We freeze the predictor
and reuse it across tasks and reliability targets. This lets us
change the decision rule or risk target through calibration
without retraining the predictor.

Given a user specified quality threshold (on the final output) for determining ``good'' and ``bad'' results,
we use early estimated quality scores and a conformally calibrated threshold for deciding which generations to continue (keep) while ensuring statistical control. 
For filtering images across prompts, we propose a procedure, related to ``learn-then-test'' approach~\cite{angelopoulos2025learn}, for controlling the probability of ``bad-among-kept'' generations below a prescribed value. % 
For seed selection within a prompt, % 
we use conformal risk control~\cite{angelopoulos2024conformal} 
to calibrate a shortlist
that retains at least one of the true top-$K$ seeds with a
prescribed marginal probability.

We evaluate our approach on four text-to-image models
(FLUX.1-dev, FLUX.1-schnell, SDXL Turbo, and SDXL Base)
\citep{flux2024,podell2024sdxl} using three image-quality metrics:
ImageReward, PickScore, and CLIPScore
\citep{xu2023imagereward,kirstain2023pickapic,hessel2021clipscore}.
Our predictor achieves the highest rank correlation with final quality on every generator (e.g., 0.95 on FLUX.1-schnell versus 0.63 for Probe-Select \citep{Guo_2026_CVPR}).
For filtering at risk targets of 0.15 and 0.20, the observed
bad-among-kept rate stays within the target in 98.1--99.5\% of repeated held-out evaluations, while denoising steps per good image drop by 24.8--49.8\% and wall-clock time by up to 39.9\%.
For seed selection, our predictor achieves a better mean rank than dedicated early-selection methods in all 18 matched comparisons, and conformal shortlisting controls the probability of missing every top-two or top-three seed at 5\% while completing fewer seeds than baselines; on FLUX.1-schnell, it completes about two of ten seeds, saving 57.7--60.7\% of denoising steps.

\section{Related Work}
\label{sec:related}
\textbf{Early quality prediction in diffusion models.}
In T2I generation, different seeds can yield images of varying quality for the same prompt, and comparing them after generation requires running each through the full denoising trajectory. 
Recent works show that intermediate states already carry information about final quality. 
Diffusion Probe~\cite{Huang_2026_CVPR} trains a lightweight CNN to
predict a final image quality metric from cross-attention maps collected during
early denoising. The authors use these predictions to compare candidate
prompts and identify promising seeds before generation is complete.
\textcolor{black}{Probe-Select~\cite{Guo_2026_CVPR} trains a lightweight network
applied on intermediate denoiser activations
to rank seeds in the same order as an external quality metric applied to the completed images. For each prompt, Probe-Select selects the top $K$
seeds by their early scores and returns the completed images for those seeds, where $K$ is set in advance.}
Our proposed quality predictor is simpler and does not require access to internal denoiser features.
The same trained predictor is used for both seed selection within a prompt and filtering across prompts without retraining.

\textbf{Conformal prediction in imaging.}
Conformal prediction (CP) \citep{vovk2005algorithmic} uses a labeled calibration set to determine a threshold on a heuristic uncertainty score such that under mild assumptions the prediction set produced at test time includes the true label with a prescribed marginal probability. 
A similar procedure applies to both classification and regression \citep{angelopoulos2021gentle,dabah2025on,fargion2026enhancing,cohen2025efficient}.
Focusing on imaging,
prior work uses CP to construct calibrated pixelwise intervals for
image-to-image regression 
tasks~\cite{angelopoulos2022image} and adapts diffusion models
to produce such intervals for inpainting and super-resolution
\cite{horwitz2022conffusion,teneggi2023trust}. 
More related to quality
assessment, \citet{wen2025conformal} use CP to bound full-reference
image-quality metrics (PSNR, LPIPS) % 
for restoration tasks,
while \citet{cosarinsky2026confic} take a similar approach for segmentation. 
These works % 
do not consider image synthesis 
and those related to diffusion models \cite{horwitz2022conffusion,teneggi2023trust} use only their final generations.
On the other hand, we focus on T2I generation, and
in our
settings, calibration guides decisions about which partially denoised
generations to complete. % 

\textbf{Conformal inference in LLMs.}
Recent works, such as conformal risk control (CRC) \citep{angelopoulos2024conformal} and learn-then-test (LTT) \citep{angelopoulos2025learn} extend CP to risks beyond coverage. An early instance of the latter concept can actually be found in selective classification~\cite{geifman2017selective} for controlling risks on non-rejected classification instances. 
Recently, these approaches have been applied to large language models (LLMs), e.g., to control the probability that a returned set contains no acceptable response \citep{quach2024conformal} or that an LLM-judge can be trusted \citep{jung2025trust}.
These works calibrate LLMs' final set of answers, while we control risks on T2I models' final outputs by intervening already during their early steps.

\begin{figure*}[t]
\centering
\resizebox{.88\textwidth}{!}{% 
\begin{tikzpicture}[
    x=1cm, y=1cm,
    font=\sffamily\footnotesize,
    flow/.style={-{Stealth[length=2.5mm]}, line width=.8pt},
    short flow/.style={-{Stealth[length=1.3mm]}, line width=.55pt},
    panel/.style={
        rounded corners=2.5mm, dash dot, line width=.8pt
    },
    strip/.style={
        rounded corners=1.1mm, align=center,
        inner xsep=2pt, inner ysep=.5pt,
        font=\sffamily\scriptsize
    },
    checkpoint/.style={
        circle, draw=black, fill=green!15,
        minimum size=2.8mm, inner sep=0pt
    },
    heading/.style={font=\sffamily\bfseries\footnotesize},
    badge/.style={
        rounded corners=1mm, fill=orange!18,
        minimum width=.48cm, minimum height=.40cm,
        inner sep=0pt, font=\sffamily\bfseries\footnotesize
    }
]

\draw[rounded corners=1.4mm, fill=orange!15, draw=brown!75!black]
    (.38,7.96) rectangle (11.60,8.51);

\begin{scope}[draw=blue!65!black, line width=.7pt]
    \draw (.81,8.34) circle (.08);
    \draw[rounded corners=.5mm]
        (.63,8.02) -- (.63,8.08)
        arc[start angle=180,end angle=0,radius=.18]
        -- (.99,8.02) -- cycle;
\end{scope}
\node[heading, anchor=west] at (1.16,8.22) {Inputs};

\begin{scope}[draw=cyan!55!black, line width=.75pt]
    \draw (2.93,8.22) circle (.12);
    \draw (2.93,8.22) circle (.047);
    \foreach \ang in {0,45,...,315}
        \draw (2.93,8.22) ++(\ang:.12) -- ++(\ang:.035);
\end{scope}
\node[anchor=west] at (3.23,8.22) {Model};
\node at (4.25,8.22) {$\cdot$};

\begin{scope}[draw=magenta!80!black, line width=.75pt]
    \draw (4.57,8.08) rectangle (4.64,8.19);
    \draw (4.68,8.08) rectangle (4.75,8.28);
    \draw (4.79,8.08) rectangle (4.86,8.37);
\end{scope}
\node[anchor=west] at (5.04,8.22) {Metric};
\node at (6.05,8.22) {$\cdot$};

\begin{scope}[draw=red!85!black, line width=.75pt]
    \draw (6.34,8.29) -- (6.72,8.29);
    \draw (6.34,8.14) -- (6.72,8.14);
    \draw[fill=orange!15] (6.60,8.29) circle (.045);
    \draw[fill=orange!15] (6.46,8.14) circle (.045);
\end{scope}
\node[anchor=west] at (6.88,8.22) {Threshold $\tau$};
\node at (8.80,8.22) {$\cdot$};
\node[anchor=west] at (9.05,8.22) {$r$};
\node at (9.55,8.22) {$\cdot$};
\node[anchor=west] at (9.80,8.22) {$\delta$};

\node[badge] at (.63,7.37) {1};
\node[heading, anchor=west] at (1.05,7.37) {Train predictor};

\node[checkpoint] (start) at (1.05,6.48) {};
\node[checkpoint] (stepa) at (3.62,6.48) {};
\node[checkpoint, fill=orange!75] (early) at (6.19,6.48) {};
\node[checkpoint] (stepb) at (8.85,6.48) {};
\node[checkpoint] (stepc) at (11.33,6.48) {};
\node[checkpoint] (stepd) at (13.61,6.48) {};

\node[font=\small] at (1.05,6.82) {$x_T$};
\node[font=\small] at (6.19,6.82) {$x_{t_0}$};
\node[font=\small] at (16.45,6.91) {$x_0$};

\begin{scope}
    \clip[rounded corners=2mm]
        (15.21,4.77) rectangle (17.68,6.53);
    \node[inner sep=0pt] at (16.445,5.65)
        {\includegraphics[width=2.47cm,height=1.76cm]
            {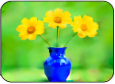}};
\end{scope}
\draw[rounded corners=2mm, line width=.7pt]
    (15.21,4.77) rectangle (17.68,6.53);

\draw[flow] (start) -- (stepa);
\draw[flow] (stepa) -- (early);
\draw[flow] (early) -- (stepb);
\draw[flow] (stepb) -- (stepc);
\draw[flow] (stepc) -- (stepd);
\draw[flow] (stepd) -- (15.21,6.48);

\node[inner sep=0pt] (preview) at (4.30,5.23)
    {\includegraphics[width=1.52cm]{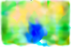}};
\node[anchor=north, font=\sffamily\footnotesize]
    at ([yshift=-1pt]preview.south) {$\hat{x}_0(x_{t_0})$};
\draw[flow, dashed] (early.south west)
    to[out=194,in=55] (preview.north);

\draw[panel, fill=violet!9, draw=magenta!80!black]
    (7.00,4.23) rectangle (11.95,5.93);
\node[heading] at (9.475,5.66) {Predictor training};

\draw[flow] (preview.east) -- (7.00,5.23);
\draw[flow] (15.21,4.93) --
    node[midway, above=2pt, font=\sffamily\bfseries\footnotesize]
    {Loss metric} (11.95,4.93);

\node[strip, fill=violet!23, text width=4.28cm, minimum height=.50cm]
    at (9.475,5.17)
    {Pair the early image with its\\early score and prompt};

\node[strip, fill=violet!23, text width=4.28cm, minimum height=.40cm]
    at (9.475,4.59) {Train to predict final score};

\draw[gray!65, densely dashed, line width=.5pt]
    (.38,4.17) -- (17.68,4.17);

\node[badge] at (.63,3.93) {2};
\node[heading, anchor=west] at (1.05,3.93)
    {Filtering via fixed-sequence testing};

\draw[panel, fill=cyan!9, draw=blue!75!black]
    (.38,.80) rectangle (5.18,3.50);
\node[heading, text=blue!50!black] at (2.78,3.22) {Tuning set};

\node[strip, fill=cyan!35, text width=3.90cm, minimum height=.56cm]
    (bad) at (2.78,2.66) {Label as bad if $y\leq\tau$};
\node[strip, fill=cyan!35, text width=3.90cm, minimum height=.61cm]
    (order) at (2.78,1.80) {Generate and order\\candidate cutoffs};
\draw[flow] (bad.south) -- (order.north);

\draw[panel, fill=orange!13, draw=red!85!orange]
    (5.90,.80) rectangle (13.13,3.50);
\node[heading, text=red!45!brown]
    at (9.515,3.23) {Calibration set};

\begin{scope}[
    calstrip/.style={
        strip, fill=orange!46, text width=6.35cm,
        minimum height=.36cm
    }
]
    \node[calstrip] (bound) at (9.515,2.78)
        {Compute Clopper--Pearson upper bound};
    \node[calstrip] (pass) at (9.515,2.24)
        {Pass if the upper bound is $\leq r$};
    \node[calstrip] (stop) at (9.515,1.70)
        {Stop at the first failure};
    \node[calstrip] (freeze) at (9.515,1.16)
        {Freeze the last passing cutoff};

    \draw[short flow] (bound.south) -- (pass.north);
    \draw[short flow] (pass.south) -- (stop.north);
    \draw[short flow] (stop.south) -- (freeze.north);
\end{scope}

\draw[panel, fill=green!8, draw=green!45!black]
    (13.88,1.14) rectangle (17.59,2.99);
\node[heading] at (15.735,2.69) {Test set};
\node[strip, fill=green!30, text width=2.0cm, minimum height=.58cm]
    at (15.735,2.06) {Apply the frozen cutoff};

\draw[flow] (5.18,2.06) -- (5.90,2.06);
\draw[flow] (13.13,2.06) -- (13.88,2.06);

\end{tikzpicture}% 
}

\caption{\textbf{Method overview.}
(1) For each generator and quality metric, we train one predictor of the final quality score from the early clean-image estimate $\hat{\mathbf{x}}_0(\mathbf{x}_{t_0})$; filtering and seed selection share it.
(2) For filtering, the tuning set fixes $\tau$ and orders the candidate cutoffs, and fixed-sequence testing on the calibration set selects a cutoff that is applied unchanged to the test set. Seed selection (Section~\ref{sec:selection}) reuses the same predictor with a conformal
shortlist.}
\label{fig:filtering-method}
\end{figure*}

\section{The Proposed Methods}
\label{sec:methods}

We separate early quality prediction from the decision rule that controls continuing the 
generation. A reusable predictor estimates final image quality score from the model's output at an early step. Its predictions can support different control tasks,
including filtering generations across prompts and selecting candidates for
a single prompt. Each task has its own calibration and decision procedure,
without retraining the predictor for each control task or risk target.

In what follows, we consider a given T2I diffusion/flow model with some default number of steps $T$, and a predetermined quality score $s$.
For a given text prompt $c$ and a random seed, the T2I model iteratively generates a sequence $\mathbf{x}_T,\mathbf{x}_{T-1},\ldots,\mathbf{x}_0$, starting at a random noise image $\mathbf{x}_T$ and ending at a clean image $\mathbf{x}_0$, which should both be perceptually plausible and agree with the prompt $c$.
These properties are measured by the given quality score $y = s(\mathbf{x}_0,c)$, which is typically associated with image and text encoders.

\subsection{Early quality prediction}

For the given T2I model, we set a fixed early denoising time point $t_0$.
We leverage the fact that an estimate of the final clean image can be constructed using the T2I model at each diffusion state (e.g., via Tweedie's formula). See Appendix~\ref{app:tweedie} for more details and formulas.
Thus, even at the early step $t_0$, we can construct a clean estimate $\hat{\mathbf{x}}_0(\mathbf{x}_{t_0})$ and use it to facilitate predicting the quality that the final $\mathbf{x}_0$ would have.

Our proposed early quality prediction is simple. It is based on a lightweight MLP, $g_\theta$, that gets as input the embeddings of $\hat{\mathbf{x}}_0(\mathbf{x}_{t_0})$ and the text prompt $c$ (using the encoders associated with the chosen quality score) and the score of the early estimate $s(\hat{\mathbf{x}}_0(\mathbf{x}_{t_0}),c)$.
The target of the MLP is the score of the final generation $y=s(\mathbf{x}_0,c)$.
See an illustration in Figure~\ref{fig:filtering-method} (top).

We train the predictor on paired early inputs and final scores, $\{(\mathbf{x}_{t_0}^{(i)},c^{(i)} ),y^{(i)}\}$.
Note that only one quality predictor is trained for each generator configuration and quality metric.
We freeze it before calibration, and reuse it for the different tasks without retraining.
Hereafter, we will use $\hat{y}(\mathbf{x}_{t_0},c)$ to denote the quality score estimated by the frozen $g_\theta$ for inputs associated with $\mathbf{x}_{t_0}$ and $c$.

\ifdefined\proposition\else\newtheorem{proposition}{Proposition}\fi

\subsection{Filtering generations across prompts}
\label{sec:filtering}

Given a large set of equally preferred prompts, the goal is to obtain good images while spending few denoising steps on generations that end up bad.
We call a generation \emph{bad} if its final score satisfies $y=s(\mathbf{x}_0,c)\le\tau$ for a prespecified threshold $\tau$, and \emph{good} otherwise.
At step $t_0$, we continue a generation if $\hat{y}(\mathbf{x}_{t_0},c)\ge\lambda$ and terminate it otherwise.
We aim to control the population fraction of bad generations among the continued ones, pooled across prompts,
\begin{equation}
R(\lambda)=\Pr\!\left(y\le\tau \,\middle|\, \hat{y}\ge\lambda\right),
\label{eq:bak-risk}
\end{equation}
where the probability is over prompts and seeds, and $R(\lambda)$ is defined for cutoffs with $\Pr(\hat{y}\ge\lambda)>0$.
Given a target risk $r$ and an error level $\delta$, we seek a cutoff $\hat\lambda$ such that $R(\hat\lambda)\le r$ with probability at least $1-\delta$.
This is the selective risk of selective classification~\cite{geifman2017selective}, with continued generations in place of accepted predictions.
Since it is a conditional probability rather than the expectation of a per-sample loss, conformal risk control~\cite{angelopoulos2024conformal} does not apply directly.
We therefore follow learn-then-test (LTT)~\cite{angelopoulos2025learn} and select $\lambda$ by multiple hypothesis testing, 
illustrated in Figure~\ref{fig:filtering-method} (bottom) and detailed in what follows.

\textbf{Data splits.}
We use a held-out set of generations $\{(\mathbf{x}_{t_0}^{(i)},\mathbf{x}_0^{(i)},c^{(i)})\}$, disjoint from the predictor's training data, and split it into a \emph{tuning set} $\mathcal{D}_{\mathrm{tune}}$ and a \emph{calibration set} $\mathcal{D}_{\mathrm{cal}}$.
The tuning set fixes everything except the final cutoff: the threshold $\tau$ (in our main experiments, the 75th percentile of final scores on $\mathcal{D}_{\mathrm{tune}}$), up to 101 candidate cutoffs, and the order $\lambda_1,\ldots,\lambda_L$ in which they are tested.
The calibration set is used only to test these candidates, and we assume that its generations are i.i.d.\ with the test generations.

\textbf{Testing a single cutoff.}
For a cutoff $\lambda$, let $n(\lambda)$ be the number of calibration generations with $\hat{y}\ge\lambda$, and $k(\lambda)$ the number of bad ones among them.
Conditional on $\mathcal{D}_{\mathrm{tune}}$ and $n(\lambda)$, the i.i.d.\ assumption gives $k(\lambda)\sim\operatorname{Binomial}\big(n(\lambda),R(\lambda)\big)$.
We test the null hypothesis $H_\lambda\colon R(\lambda)>r$ with the one-sided Clopper--Pearson upper confidence bound~\cite{clopper1934use,jung2025trust} at level $1-\delta$,
\begin{equation}
U_\delta(\lambda)=
\begin{cases}
\mathrm{Beta}^{-1}\big(1-\delta;\,k+1,\,n-k\big), & k<n,\\
1, & k=n,
\end{cases}
\label{eq:cp-bound}
\end{equation}
where $k=k(\lambda)$, $n=n(\lambda)$, the case $k=n$ includes $n=0$, and $\mathrm{Beta}^{-1}(q;a,b)$ is the $q$-quantile of the $\mathrm{Beta}(a,b)$ distribution, which can be easily computed, e.g., via \texttt{scipy}.
For any fixed $\lambda$, this bound satisfies $\Pr(U_\delta(\lambda)<R(\lambda))\le\delta$.
We say that $\lambda$ \emph{passes} if $U_\delta(\lambda)\le r$, which is equivalent to rejecting $H_\lambda$ with an exact one-sided binomial test at level $\delta$.

\textbf{Cutoff selection by fixed-sequence testing.}
On $\mathcal{D}_{\mathrm{tune}}$, we sort the candidate cutoffs by increasing tuning-set Clopper--Pearson bound, so that cutoffs with the strongest evidence of low risk are tested first.
We freeze this order and then test $\lambda_1,\lambda_2,\ldots$ on $\mathcal{D}_{\mathrm{cal}}$, stopping at the first cutoff that fails to pass.
Testing also stops at a cutoff that keeps fewer than a minimum number of calibration generations.
We return as $\hat{\lambda}$ the last passed cutoff. If no cutoff passes, no $\hat{\lambda}$ is returned (a fallback is proposed below). 
We use $\delta=0.05$ throughout.
\begin{proposition}[Bad-among-kept control]
\label{prop:filtering}
Suppose the predictor is fixed independently of $\mathcal{D}_{\mathrm{tune}}$ and $\mathcal{D}_{\mathrm{cal}}$, and the calibration and test generations are i.i.d.
Then, conditional on $\mathcal{D}_{\mathrm{tune}}$, for $\hat\lambda$ selected as above, we have
\[
\Pr\big(% 
R(\hat\lambda)>r\big)\le\delta,
\]
where the probability is over $\mathcal{D}_{\mathrm{cal}}$. Hence the bound also holds unconditionally (after averaging over $\mathcal{D}_{\mathrm{tune}}$).
\end{proposition}

\noindent\textit{Proof.}
Given $\mathcal{D}_{\mathrm{tune}}$, the order $\lambda_1,\ldots,\lambda_L$ is fixed.
If $R(\lambda_j)\le r$ for all $j$, the claim holds trivially.
Otherwise, let $j^\star=\min\{j:R(\lambda_j)>r\}$, which depends only on the order and the population risks.
A returned cutoff with risk above $r$ has position at least $j^\star$.
Since testing stops at the first failure and the returned cutoff passed, $\lambda_{j^\star}$ must also have passed, i.e., $U_\delta(\lambda_{j^\star})\le r<R(\lambda_{j^\star})$.
Because $\lambda_{j^\star}$ is fixed given $\mathcal{D}_{\mathrm{tune}}$, this event has probability at most $\delta$ by the coverage of~\eqref{eq:cp-bound}.
\hfill$\square$

Each cutoff is tested at the full level $\delta$ without a multiplicity correction because testing stops at the first failure, and the argument requires neither monotonicity of $R(\lambda)$ nor independence between tests.
Note that the guarantee concerns the population risk $R(\hat\lambda)$; on a finite test set, the observed bad-among-kept rate fluctuates around it.

\textcolor{black}{In practice, % 
if the above procedure does not return $\hat{\lambda}$,
we use the first cutoff that does not pass.
Yet, in our experiments, at $r=0.15$, a fallback was required 
in fewer than 10 out of 1{,}000 repetitions. At $r=0.20$, no repetition required a fallback. Empirically, the filtering demonstrated gains even with a fallback.}

\subsection{Selecting seeds within a prompt}
\label{sec:selection}

For a single prompt $c$, best-of-$M$ generation runs $M$ seeds to completion and returns the image with the highest final score.
Instead, we run all $M$ seeds only to step $t_0$, compute their predicted final scores $\hat{y}_1,\ldots,\hat{y}_M$ with the same frozen predictor used for filtering, and complete only some of them.
The simplest rule completes only the seed with the highest prediction (\emph{top-one selection}).
Prior work ranks seeds early using internal denoiser features and completes a fixed number of the top-ranked ones~\cite{Huang_2026_CVPR,Guo_2026_CVPR}.
A fixed number cannot adapt to how reliable the early ranking is for a given prompt, and it provides no guarantee of keeping a strong seed.

\textbf{Adaptive shortlists.}
We let the number of completed seeds vary across prompts.
Let $X=\big(c,\{\mathbf{x}_{t_0}^{(i)}\}_{i=1}^{M}\big)$ denote a prompt together with its pool of early states, and let $T_K(X)$ be the set of the $K$ seeds with the highest final scores.
We measure the gap of seed $i$ from the leading prediction relative to the spread of predictions in the pool,
\begin{equation}
d_i=\frac{\max_j\hat{y}_j-\hat{y}_i}{\max_j\hat{y}_j-\min_j\hat{y}_j},
\label{eq:gap}
\end{equation}
with $d_i=0$ for all $i$ if all predictions are equal, and we shortlist $S_\gamma(X)=\{i:d_i\le\gamma\}$ for a threshold $\gamma\in[0,1]$.
The shortlist always contains the leading seed and grows with $\gamma$; up to ties, $\gamma=0$ recovers top-one selection, and $\gamma=1$ recovers best-of-$M$.
We complete the shortlisted seeds and return the one with the highest final score.
Thus, the returned image is among the top $K$ if and only if $S_\gamma(X)\cap T_K(X)\neq\varnothing$, and we call the complementary event (empty intersection) a \emph{failure}.
Similarly to conformal language modeling~\cite{quach2024conformal}, which calibrates a set of sampled responses to contain an acceptable one, we calibrate $\gamma$ so that failures are rare.

\textbf{Calibration with conformal risk control.}
The failure indicator $\ell(\gamma;X)=\mathbf{1}\{S_\gamma(X)\cap T_K(X)=\varnothing\}$ is a binary loss that is non-increasing in $\gamma$ and vanishes at $\gamma=1$.
Its expectation, the failure probability, can therefore be controlled with conformal risk control (CRC)~\cite{angelopoulos2024conformal}.
We complete and score all $M$ seeds for each of $n$ calibration prompts, disjoint from the predictor's training data, and let $F(\gamma)=\sum_{j=1}^{n}\ell(\gamma;X_j)$ count the calibration failures.
For a target failure probability $\alpha$, we set
\begin{equation}
\hat\gamma=\min\Big\{\gamma\in[0,1]:\frac{F(\gamma)+1}{n+1}\le\alpha\Big\},
\label{eq:crc}
\end{equation}
where the added one accounts for the worst-case loss on a new prompt.
If no $\gamma$ qualifies, we set $\hat\gamma=1$ and complete the full pool.

\begin{proposition}[Top-$K$ coverage]
\label{prop:selection}
Suppose the calibration pools and a new pool $X$ are exchangeable (e.g., i.i.d.), and the predictor is fixed independently of them. Then
\[
\Pr\big(S_{\hat\gamma}(X)\cap T_K(X)=\varnothing\big)\le\alpha,
\]
where the probability is over the calibration set and $X$. That is, the returned image is among the top $K$ of the new pool with probability at least $1-\alpha$.
\end{proposition}

This follows from the CRC guarantee~\cite{angelopoulos2024conformal} with the loss bounded by one.
Because the loss is binary,~\eqref{eq:crc} coincides with split conformal prediction~\cite{vovk2005algorithmic,angelopoulos2021gentle} on the per-prompt conformity score $e(X)=\min_{i\in T_K(X)}d_i$, the smallest threshold at which the shortlist reaches a top-$K$ seed: $\hat\gamma$ is the $\lceil(n+1)(1-\alpha)\rceil$-th smallest conformity score in the calibration set.

\section{Experiments}
\label{sec:experiments}

We evaluate three questions: how accurately the early predictor anticipates final quality (Section~\ref{sec:prediction-experiments_}), whether filtering across prompts meets its bad-among-kept target and how much computation it saves (Section~\ref{sec:filtering-experiments_}), and how seed selection within a prompt compares with dedicated early-selection methods (Section~\ref{sec:seed-selection-experiments_}).

\subsection{Experimental setup}
\label{sec:setup_}

\textbf{Generators and checkpoints.}
We use SDXL Turbo, SDXL Base~\cite{podell2024sdxl}, FLUX Schnell, and FLUX Dev~\cite{flux2024}. We write $t/T$ for an early checkpoint at step $t$ of a $T$-step schedule ($t=T-t_0$ with the above notation $t_0$ for setups with time index decreasing along the denoising trajectory). Filtering uses $1/4$ for SDXL Turbo and FLUX Schnell and $10/50$ for FLUX Dev. Seed selection additionally uses $5/25$ for SDXL Base and FLUX Dev to match the protocols of the baselines Probe-Select \citep{Guo_2026_CVPR} and Diffusion Probe \citep{Huang_2026_CVPR}. 

\textbf{Quality metrics.}
We use ImageReward~\cite{xu2023imagereward}, PickScore~\cite{kirstain2023pickapic}, and CLIPScore~\cite{hessel2021clipscore}. The main text reports ImageReward and PickScore; CLIPScore results are qualitatively similar and appear in Appendix~\ref{app:results}.

\textbf{Prompts and data.}
Prompts are MS COCO captions~\cite{lin2014coco}. For each generator configuration, we collect 20,000 prompt--seed trajectories for predictor development, each pairing the early estimate $\hat{\mathbf{x}}_0(\mathbf{x}_{t_0})$ with the completed image $\mathbf{x}_0$, both scored by the chosen quality metric. Calibration and evaluation (test) use separate data, disjoint from the predictor's training set: about 20,000 additional prompt--seed generations for filtering, and 2,000 prompts with a full pool of candidate seeds each for seed selection.
More details appear below per task.

\textbf{Compute accounting.}
We measure compute in denoiser function evaluations (NFEs). Out of $N$ attempted generations, suppose the filter continues $A$, of which $G_{\mathrm{filt}}$ are good. It spends $Nt+A(T-t)$ NFEs, whereas completing every attempt spends $NT$ NFEs and yields $G_{\mathrm{full}}$ good outputs. We report the NFE reduction per good output,
$100\bigl(1-\frac{[Nt+A(T-t)]/G_{\mathrm{filt}}}{NT/G_{\mathrm{full}}}\bigr)$,
which penalizes good generations that the filter terminates. It excludes the cost of decoding the early clean image estimate (recall, these are latent space generators) and scoring it using the quality predictor, which the wall-clock comparison in Section~\ref{sec:filtering-experiments_} includes.

\subsection{Early quality prediction}
\label{sec:prediction-experiments_}

\textbf{Predictor.}
The predictor $g_\theta$ is an MLP with two hidden layers of 256 units, each followed by layer normalization, GELU, and dropout ($p=0.15$). Its inputs are the embeddings of the early estimate and of the prompt, and the early score $s(\hat{\mathbf{x}}_0(\mathbf{x}_{t_0}),c)$. Two linear heads, $\mu_\theta$ and $\sigma_\theta$, predict the mean and log standard deviation of the standardized difference between the final and early scores. For each generator configuration and quality metric, we train on
16,000 prompt--seed % 
tuples $\{(\mathbf{x}_{t_0}^{(i)},c^{(i)} ),y^{(i)}\}$,
and use 4,000 for validation. We minimize the Gaussian negative log-likelihood with AdamW (batch size 128, learning rate $3\times10^{-4}$, weight decay $10^{-4}$) for 100 epochs and keep the checkpoint with the lowest validation loss.
The estimated final score is set as $\hat{y}(\mathbf{x}_{t_0},c) = s(\hat{\mathbf{x}}_0(\mathbf{x}_{t_0}),c) + \mu_\theta(\mathbf{x}_{t_0},c)$, with $\mu_\theta$ de-standardized.
Using the standard deviation head $\sigma_\theta$ did not yield significant gains in our experiments. 

\textbf{Results.}
Table~\ref{tab:early-quality-prediction_} compares our predictor with
Probe-Select and Diffusion Probe on the same candidates for the ImageReward score, using 10 seeds for each of 1,000 held-out prompts per generator. We compute Spearman correlation between each method's early predicted scores and the measured final scores across the prompt's 10 seeds, and average it over the 1,000 prompts.
\textcolor{black}{Since Spearman correlation compares the induced rankings, % 
it applies to Probe-Select, which outputs a candidate ranking.} % 
We also report RMSE between early predicted scores and final scores averaged over the entire 10,000 prompt--seed instances (not applicable for Probe-Select). 

Our predictor achieves the highest Spearman correlation among the
methods evaluated on each generator. On FLUX Schnell, it reaches
$\rho=0.95$, compared with $0.63$ for Probe-Select and $0.25$ for
Diffusion Probe. On SDXL Turbo, the corresponding correlations are
$0.82$, $0.59$, and $0.18$. The smallest gap is on SDXL Base
($0.51$ for ours versus $0.46$ for Probe-Select). Our predictor also
reduces RMSE relative to Diffusion Probe on FLUX Schnell
($0.22$ versus $0.66$) and SDXL Turbo ($0.47$ versus $0.77$).
FLUX Schnell has the highest keep rates in our main filtering
experiments and shows the largest gains in top-one seed selection.

\textcolor{black}{We focus here on ImageReward % 
because it was used for the originally pretrained Diffusion Probe % 
and 
Probe-Select.}
\textcolor{black}{In Appendix~\ref{app:results}, we report early prediction results for PickScore and CLIPScore. We also demonstrate the improved accuracy of our $\hat{y}(\mathbf{x}_{t_0},c)$ estimation compared to the early baseline $s(\hat{\mathbf{x}}_0(\mathbf{x}_{t_0}),c)$.}

\begin{table}[t]
\centering
\caption{\textbf{Early prediction of final ImageReward.}
For each generator and method, we compute Spearman correlation between predicted and final scores across 10 seeds per prompt, then average over 1,000 prompts. We compute RMSE over all 10,000 prompt--seed instances.}
\label{tab:early-quality-prediction_}
\scriptsize
\setlength{\tabcolsep}{3pt}
\renewcommand{\arraystretch}{0.95}
\begin{tabular}{@{}llrr@{}}
\toprule
Model & Method & $\rho$ $\uparrow$ & RMSE $\downarrow$ \\
\midrule
\multirow{3}{*}{SDXL Turbo (1/4)}
& Ours            & 0.8173 & 0.4696 \\
& Diffusion Probe & 0.1836 & 0.7740 \\
& Probe-Select    & 0.5853 & \textemdash \\
\midrule
\multirow{3}{*}{FLUX Schnell (1/4)}
& Ours            & 0.9509 & 0.2156 \\
& Diffusion Probe & 0.2518 & 0.6647 \\
& Probe-Select    & 0.6299 & \textemdash \\
\midrule
\multirow{2}{*}{SDXL Base (5/25)}
& Ours            & 0.5078 & 0.7325 \\
& Probe-Select    & 0.4567 & \textemdash \\
\midrule
\multirow{2}{*}{FLUX Dev (5/25)}
& Ours                      & 0.7209    & 0.4919 \\
& Diffusion Probe & $-0.0117$ & 0.8126 \\
\bottomrule
\end{tabular}
\end{table}

\subsection{Filtering generations across prompts}
\label{sec:filtering-experiments_}

\begin{figure}[t]
    \centering
    \includegraphics[width=\columnwidth,height=0.78\textheight,keepaspectratio]
        {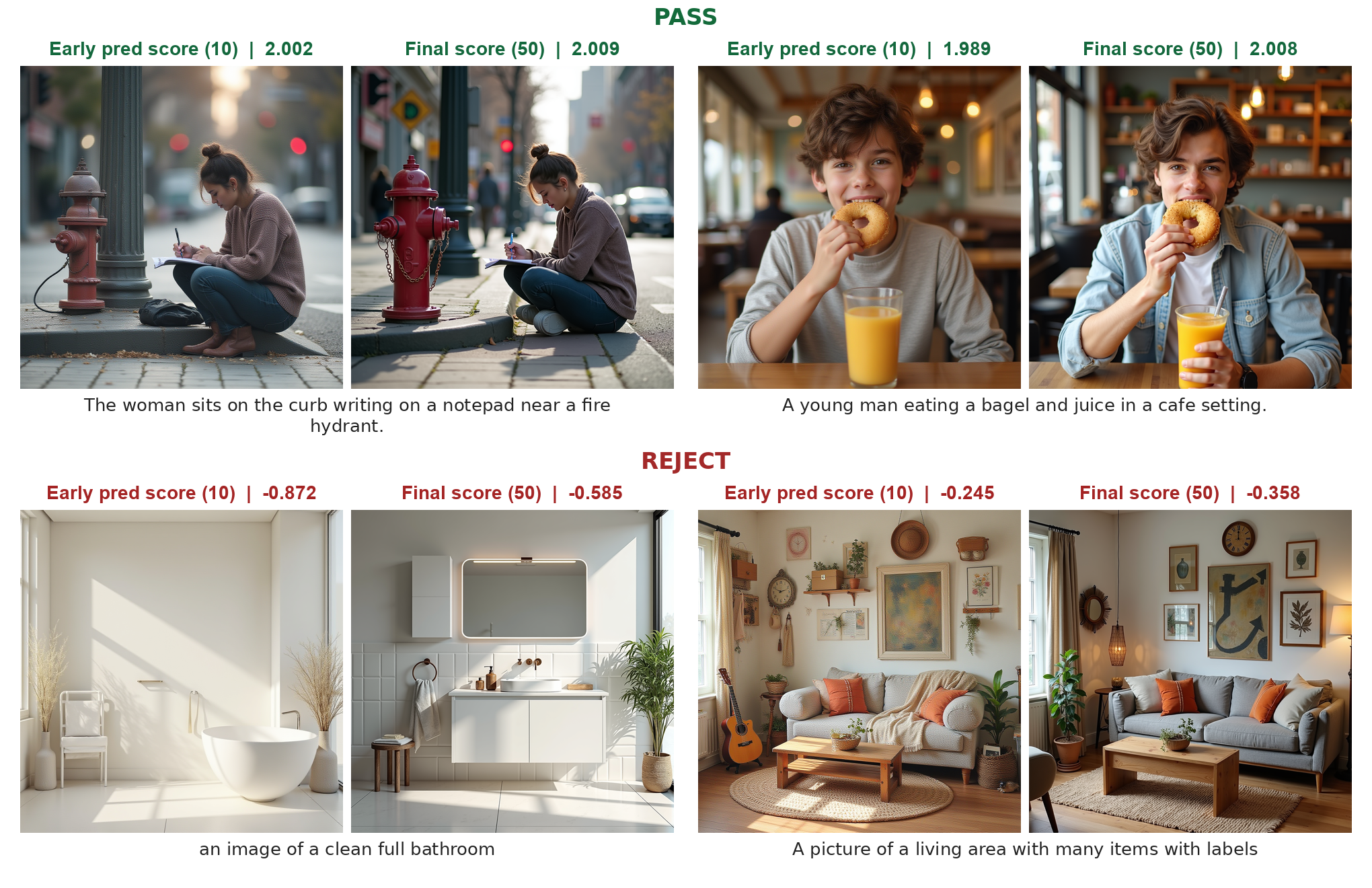}
\vspace{-6mm}
\caption{\textbf{Examples of early filtering decisions for FLUX Dev and ImageReward.}
\textcolor{black}{
Top row: generations that passed the filter.  Bottom row: generations that were rejected early, but were run to completion for illustration. Each row pairs an early image (step 10) with its corresponding final image (step 50).
It can be noticed that the rejected generations match their prompts less closely.}}

    \label{fig:filtering-pass-reject_}
\end{figure}

\textbf{Protocol.}
We filter generations of SDXL Turbo, FLUX Schnell, and FLUX Dev under ImageReward and PickScore, with target risks $r\in\{0.15,0.20\}$ and $\delta=0.05$. In each of 1,000 repetitions, we randomly split the filtering pool into $\mathcal{D}_{\mathrm{tune}}$ (2,000 generations), $\mathcal{D}_{\mathrm{cal}}$ (5,000), and a test set (the remaining 13,000). As described in Section~\ref{sec:filtering}, $\mathcal{D}_{\mathrm{tune}}$ sets $\tau$ to the 75th percentile of its final scores, so that good generations are those expected in the top quartile, and it fixes the candidate cutoffs and their testing order. $\mathcal{D}_{\mathrm{cal}}$ is used only for fixed-sequence testing, and the test set only for evaluation. Figure~\ref{fig:filtering-pass-reject_} shows example decisions.

\textbf{Metrics.}
We apply each returned cutoff to the test set and record \emph{kept}, the percentage of generations continued; \emph{bad/kept}, the observed fraction of bad generations among them; and NFE reduction per good output. \emph{Test success} is the percentage of repetitions whose observed bad/kept rate is at most $r$. \cref{prop:filtering} bounds the population risk $R(\hat\lambda)$, so the observed rate fluctuates around it, and test success at or above $1-\delta=95\%$ is the expected behavior. All averages include repetitions that exceed the target on the test set.

\textbf{Results.}
Table~\ref{tab:filtering-main_} shows that test success ranges from 98.1\% to 99.5\% across all 12 settings. The mean observed bad/kept rate is 11.4--12.1\% at $r=0.15$ and 16.4--17.0\% at $r=0.20$, so the calibrated filters are conservative, as expected from a high-probability bound. Filtering reduces NFEs per good output by 24.8--49.8\% on average. Savings follow predictor accuracy (Table~\ref{tab:early-quality-prediction_}): on FLUX Schnell, the filter keeps 24--27\% of generations and saves 47--50\%, whereas on SDXL Turbo and FLUX Dev it keeps 13--20\% and saves 25--40\%, with high variance across repetitions for ImageReward. 
\textcolor{black}{In Appendix~\ref{app:results} we report results for a stricter risk target as well as results for CLIPScore.} 

\begin{table*}[t]
\centering
\caption{\textbf{Filtering generations across prompts.}
Each setting uses 1,000 repetitions. We report means and sample standard
deviations across repetitions, with standard deviations in
percentage points. Test success is the percentage of repetitions
whose observed bad-among-kept rate is at most $r$. NFE reduction is
measured per good image relative to completing every generation.}
\label{tab:filtering-main_}

\vspace{-1mm}
\scriptsize
\setlength{\tabcolsep}{5pt}
\newcommand{\filtermeansd}[2]{\ensuremath{#1\,{\color{gray}\pm #2}}}

\begin{adjustbox}{max width=\textwidth}
\begin{tabular}{@{}llrrrrc@{}}
\toprule
Generator & Metric & Target $r$ & Test success (\%) &
Kept (\%) & Bad/kept (\%) & NFE reduction (\%) \\
\midrule
\multirow{4}{*}{SDXL Turbo}
 & \multirow{2}{*}{ImageReward} & 0.15 & 98.80 & \filtermeansd{14.07}{2.03} & \filtermeansd{11.51}{1.83} & \filtermeansd{24.81}{39.99} \\
 & & 0.20 & 98.50 & \filtermeansd{18.70}{1.76} & \filtermeansd{16.48}{1.77} & \filtermeansd{37.18}{2.54} \\
\cmidrule(l){2-7}
 & \multirow{2}{*}{PickScore} & 0.15 & 98.90 & \filtermeansd{15.77}{1.60} & \filtermeansd{11.57}{1.52} & \filtermeansd{33.48}{2.36} \\
 & & 0.20 & 99.40 & \filtermeansd{20.00}{1.66} & \filtermeansd{16.43}{1.53} & \filtermeansd{39.83}{1.34} \\
\midrule
\multirow{4}{*}{FLUX Dev}
 & \multirow{2}{*}{ImageReward} & 0.15 & 98.10 & \filtermeansd{13.11}{1.59} & \filtermeansd{11.37}{1.69} & \filtermeansd{26.57}{40.67} \\
 & & 0.20 & 98.70 & \filtermeansd{17.50}{1.85} & \filtermeansd{16.42}{1.86} & \filtermeansd{33.88}{40.87} \\
\cmidrule(l){2-7}
 & \multirow{2}{*}{PickScore} & 0.15 & 99.50 & \filtermeansd{15.51}{1.38} & \filtermeansd{11.54}{1.53} & \filtermeansd{35.23}{1.66} \\
 & & 0.20 & 99.50 & \filtermeansd{19.07}{1.43} & \filtermeansd{16.39}{1.58} & \filtermeansd{38.75}{1.05} \\
\midrule
\multirow{4}{*}{FLUX Schnell}
 & \multirow{2}{*}{ImageReward} & 0.15 & 99.40 & \filtermeansd{24.40}{1.41} & \filtermeansd{12.10}{1.18} & \filtermeansd{49.41}{0.70} \\
 & & 0.20 & 99.00 & \filtermeansd{27.29}{1.56} & \filtermeansd{16.92}{1.46} & \filtermeansd{49.75}{0.78} \\
\cmidrule(l){2-7}
 & \multirow{2}{*}{PickScore} & 0.15 & 99.50 & \filtermeansd{24.38}{1.35} & \filtermeansd{12.08}{1.24} & \filtermeansd{49.41}{0.74} \\
 & & 0.20 & 98.80 & \filtermeansd{27.24}{1.41} & \filtermeansd{16.99}{1.37} & \filtermeansd{46.97}{0.87} \\
\bottomrule
\end{tabular}
\end{adjustbox}
\vspace{-2mm}
\end{table*}

\textbf{Size of the calibration set.}
In Appendix~\ref{app:results} we present results for
varied $|\mathcal{D}_{\mathrm{cal}}|$ for SDXL Turbo with PickScore. With 1,000 calibration generations, the Clopper--Pearson bounds are wide, so only very selective cutoffs pass: the filters keep about 8\% of generations and mean savings are negative. With 3,000 generations, mean savings reach 30.4\% at $r=0.15$ and 37.4\% at $r=0.20$. Beyond our default of 5,000, gains are small: doubling to 10,000 adds 1.3 and 0.6 percentage points, respectively.

\textbf{Wall-clock time.}
We run our filter and a baseline that completes every candidate until each produces 250 images with final PickScore above $\tau$ associated with the 75th percentile. % 
(The results are deferred to Appendix~\ref{app:results} due to space limitation.)
Filtering reduces wall-clock time by 39.9\% on FLUX Schnell, 36.5\% on FLUX Dev, and 14.7\% on SDXL Turbo, while 8--16\% of its completed images are bad, compared with 72--74\% for the baseline.

\subsection{Seed selection within a prompt}
\label{sec:seed-selection-experiments_}

\textbf{Protocol.}
We follow the protocol of each baseline. Against Diffusion Probe~\cite{Huang_2026_CVPR}, each prompt has ten candidate seeds and the shortlist targets the top $K=3$. On FLUX Dev ($5/25$), we adapt the authors' released checkpoint, which scores seeds after seven steps, while our predictor scores them after five. On SDXL Turbo and FLUX Schnell ($1/4$), we retrain Diffusion Probe, and both methods score after the first step. Against Probe-Select~\cite{Guo_2026_CVPR}, each prompt has five seeds and the shortlist targets the top $K=2$, on SDXL Base ($5/25$) as in its main experiment and on SDXL Turbo and FLUX Schnell ($1/4$). Within each comparison, all methods see the same seeds for each prompt. In \emph{top-one} selection, each method completes only its highest-scoring seed.

\textcolor{black}{The highest-scoring seeds for a prompt can differ by only a few hundredths or thousandths of a point. An exact top-one match treats
even these small differences as decisive. We therefore use top-two
and top-three targets in the CRC experiments to assess whether
shortlisting preserves a near-best candidate. For CRC, we match the candidate-pool size of
each baseline comparison. In the five-seed comparison with
Probe-Select~\cite{Guo_2026_CVPR}, we target a top-two finish. In the ten-seed comparison
with Diffusion Probe~\cite{Huang_2026_CVPR}, we target a top-three finish. In each setting,
we calibrate the shortlist threshold $\hat\gamma$ on 1,000 separate prompts
with a target marginal failure probability of $\alpha=0.05$.
A failure occurs when the shortlist contains none of the $K$
highest-scoring candidates by measured final score, where $K=2$
for the five-seed pool and $K=3$ for the ten-seed pool. We complete the shortlisted
seeds and return the image with the highest measured score. The
Oracle completes the entire candidate pool and returns its
highest-scoring image.}

\textbf{Metrics.}
We report the mean final score of the returned image and its mean rank within the prompt's pool (rank 1 is best). Success is the fraction of prompts whose returned image ranks first (top-one) or within the top $K$ (CRC). We also report the number of completed seeds and denoising steps saved relative to the Oracle, excluding scoring overhead. % 

\textbf{Top-one selection.}
Our predictor achieves a lower mean rank than the corresponding baseline in all 18 matched comparisons (two pool sizes, three generators, three metrics) in Tables~\ref{tab:selection-imagereward_} and \ref{tab:probeselect-pickscore_} and Appendix~\ref{app:results}. The gap is largest on FLUX Schnell with ten seeds, where our method returns the best seed for 53.3\% of prompts under ImageReward and 50.3\% under PickScore. Diffusion Probe does so for 11.3\% and 11.1\%, close to the 10\% expected from a random choice, at the same 67.5\% step savings. On SDXL Base, our method and Probe-Select are nearly tied and both only modestly exceed the 20\% success of a random choice, matching their similar correlations in Table~\ref{tab:early-quality-prediction_}.

\textbf{Conformal shortlists.}
With ten seeds, our CRC shortlists reach a mean rank of 1.35--1.53 and an observed top-three success of 94.7--96.7\%. Their cost reflects ranking quality: on FLUX Schnell they complete about two seeds and save 57.7\% of denoising steps, on SDXL Turbo about five seeds (38.0\%), and on FLUX Dev about six (18.7\%). Because CRC calibrates every scorer to the same target, the shortlist size measures how informative the early scores are. 
With Diffusion Probe's scores, the shortlist needs 6.0--7.0 seeds and saves 11.6--30.0\%, % 
with a similar mean rank on SDXL Turbo and a worse one on the FLUX models.
With five seeds, our shortlists complete fewer seeds than Probe-Select's in all three settings. On FLUX Schnell, for example, our shortlists complete 1.7 seeds instead of about 3.5 and save 50.1\% instead of 22.2\%. 
Some observed success rates fall slightly below 95\%. % 
The guarantee in \cref{prop:selection} holds marginally over the calibration draw and a new prompt, whereas each reported rate comes from a single calibration split and 1,000 test prompts. Together, these two sources of sampling variability give the observed rate a standard deviation of roughly one percentage point, so deviations of this size are consistent with the guarantee.

In Appendix~\ref{app:results}, we present qualitative examples of the shortlists and the selected seeds for several prompts.

 \subsection{Quality prediction without metric evaluation}
\label{sec:witoht_early_score}

{\color{black}
The quality metrics considered in this work are publicly available and computationally
lightweight relative to the generative models themselves. In broader applications, however, quality assessment may involve more complex scoring protocols or require human expert evaluations.
Motivated by such settings, we investigate whether our framework
can perform effectively with an early quality predictor that does not require explicit evaluation of the quality metric on the early clean-image estimate $\hat{\mathbf{x}}_0(\mathbf{x}_{t_0})$.
In this setting, the quality metric evaluation is needed for obtaining labels for predictor training and calibration. 
Importantly, however, \emph{it is not required for making early filtering or shortlisting decisions at test time with statistical guarantees}, which remain valid under the same assumptions.

To this end, we replace the ``residual predictor'' described in
Section \ref{sec:prediction-experiments_} with a ``direct predictor'' % 
that takes as input the embeddings of the prompt and $\hat{\mathbf{x}}_0(\mathbf{x}_{t_0})$, but not
the quality score of the latter (details in Appendix~\ref{app:no_early_score}).
We retain the same control and calibration procedures.

Our results demonstrate that our framework can effectively
perform both early filtering and candidate selection using the direct predictor.
For
ImageReward, the direct predictor achieves comparable performance to the residual predictor
across all three generators in both filtering and candidate
selection. At a target risk of $20\%$, it achieves computational savings
of $49.0\%$, $39.1\%$, and $33.5\%$ on FLUX Schnell, SDXL Turbo,
and FLUX Dev, respectively. For candidate selection, the direct
predictor matches or slightly exceeds the selection success of
the original residual predictor across all three generators,
with absolute differences in Spearman correlation of at most
$0.0015$. For PickScore, the direct predictor also 
yields certified filtering policies
across all three generators, although the residual
predictor achieves higher filtering efficiency and selection
success.
Detailed results and implementation
details are provided in Appendix~\ref{app:no_early_score}.
}

\section{Conclusion}

We presented a framework for deciding which text-to-image generations
to complete using predictions from an early denoising checkpoint.
For each generator configuration and quality metric, the same trained
predictor supports different tasks without retraining. Across prompts,
fixed-sequence testing limits the probability of returning a filter
whose population fraction of bad images among continued generations
exceeds the target. Within a prompt, conformal risk control calibrates
a shortlist to limit the marginal probability of missing every seed
in the true top $K$.

In our main filtering experiments, early termination reduced
denoising steps per good output by up to 49.8\%. In seed
selection experiments, our top-one selector surpasses Diffusion Probe and Probe-Select. Conformal shortlisting improved the rank of the returned image by completing additional candidates.
Our experiments use a fixed checkpoint $t_0$ for each generator configuration. A natural next step is to decide when to score each
generation, so that ambiguous candidates can receive more denoising steps before a decision is made. This would require calibrating a rule
that inspects a trajectory more than once. Another direction is to
study how the guarantees transfer across prompt distributions and how much recalibration these changes require.

\begin{table*}[t!]
\centering
\caption{\textbf{Ten-seed selection evaluated with ImageReward.}
Each prompt has ten candidate seeds. Success means returning the highest-scoring seed in the top-one block and a seed among the three
highest-scoring in the CRC block. Rank is measured within each prompt's
pool, with rank 1 denoting the best seed. Completed counts seeds run to
completion; the Oracle completes all ten. Where shown, sample standard
deviations are computed across 1,000 evaluation prompts; SDs for steps
saved are in percentage points. For the Oracle, only the final-score SD
is shown.}
\label{tab:selection-imagereward_}

\scriptsize
\setlength{\tabcolsep}{5pt}
\providecommand{\filtermeansd}[2]{\ensuremath{#1\,{\color{gray}\pm #2}}}
\providecommand{\oraclecell}[1]{{\color{gray}#1}}

\begin{adjustbox}{max width=\textwidth}
\begin{tabular}{@{}llrrrrr@{}}
\toprule
Generator & Method & Final score $\uparrow$ & Mean rank $\downarrow$ &
Success (\%) $\uparrow$ & Completed $\downarrow$ & Steps saved (\%) $\uparrow$ \\
\midrule
\multicolumn{7}{@{}l}{\textbf{Top-one selection out of ten}} \\
\midrule
\multirow{3}{*}{SDXL Turbo ($1/4$)}
 & Ours
 & \filtermeansd{1.0244}{0.6817} & \filtermeansd{4.000}{2.652}
 & 22.2 & 1 & 67.5 \\
 & Diffusion Probe
 & \filtermeansd{0.8185}{0.7987} & \filtermeansd{5.461}{2.904}
 &10.9 & 1 & 67.5 \\
 & \oraclecell{Oracle} & \oraclecell{\filtermeansd{1.3168}{0.5054}}
 & \oraclecell{1.000} & \oraclecell{100.0} & \oraclecell{10} & \oraclecell{0.0} \\
\midrule
\multirow{3}{*}{FLUX Schnell ($1/4$)}
 & Ours
 & \filtermeansd{1.3866}{0.4598} & \filtermeansd{1.960}{1.428}
 & 53.3& 1 & 67.5\\
 & Diffusion Probe
 & \filtermeansd{1.0384}{0.6917} & \filtermeansd{5.414}{2.881}
 & 11.3 & 1 & 67.5 \\
 & \oraclecell{Oracle} & \oraclecell{\filtermeansd{1.4419}{0.4264}}
 & \oraclecell{1.000} & \oraclecell{100.0} & \oraclecell{10} & \oraclecell{0.0} \\
\midrule
\multirow{3}{*}{FLUX Dev ($5/25$)}
 & Ours
 & \filtermeansd{1.1227}{0.6644} & \filtermeansd{4.784}{2.887}
 & 16.5& 1 & 70.0 \\
 & Diffusion Probe
 & \filtermeansd{1.0496}{0.6768} & \filtermeansd{5.566}{2.912}
 & 10.1 & 1 & 62.5 \\
 & \oraclecell{Oracle} & \oraclecell{\filtermeansd{1.4453}{0.4317}}
 & \oraclecell{1.000} & \oraclecell{100.0} & \oraclecell{10} & \oraclecell{0.0} \\
\midrule
\multicolumn{7}{@{}l}{\textbf{CRC selection targeting the top three out of ten}
 ($\alpha=0.05$)} \\
\midrule
\multirow{3}{*}{SDXL Turbo ($1/4$)}
 & Ours + CRC
 & \filtermeansd{1.2605}{0.5605} & \filtermeansd{1.506}{1.044}
 & 94.7 & \filtermeansd{4.934}{1.926}
 & \filtermeansd{38.0}{14.44} \\
 & Diffusion Probe + CRC & \filtermeansd{1.2575}{0.5469} & \filtermeansd{1.476}{0.875} & 96.4 & \filtermeansd{6.747}{1.503} & \filtermeansd{24.4}{11.27} \\
 & \oraclecell{Oracle} & \oraclecell{\filtermeansd{1.3168}{0.5054}}
 & \oraclecell{1.000} & \oraclecell{100.0} & \oraclecell{10} & \oraclecell{0.0} \\
\midrule
\multirow{3}{*}{FLUX Schnell ($1/4$)}
 & Ours + CRC
 & \filtermeansd{1.4208}{0.4453} & \filtermeansd{1.354}{0.908}
 & 96.7 & \filtermeansd{2.310}{1.483}
 & \filtermeansd{57.7}{11.12} \\
 & Diffusion Probe + CRC & \filtermeansd{1.3918}{0.4552} & \filtermeansd{1.637}{1.086} & 94.2 & \filtermeansd{5.999}{1.777} & \filtermeansd{30.0}{13.33} \\
 & \oraclecell{Oracle} & \oraclecell{\filtermeansd{1.4419}{0.4264}}
 & \oraclecell{1.000} & \oraclecell{100.0} & \oraclecell{10} & \oraclecell{0.0} \\
\midrule
\multirow{3}{*}{FLUX Dev ($5/25$)}
& Ours + CRC
& \filtermeansd{1.3996}{0.4704} & \filtermeansd{1.531}{1.035}
& 94.7 & \filtermeansd{6.127}{1.860} & \filtermeansd{18.7}{18.60} \\
& Diffusion Probe + CRC
& \filtermeansd{1.3124}{0.4514} & \filtermeansd{1.826}{1.091}
& 94.1 & \filtermeansd{6.984}{1.410} & \filtermeansd{11.6}{19.10} \\
& \oraclecell{Oracle}
& \oraclecell{\filtermeansd{1.4453}{0.4317}}
& \oraclecell{1.000} & \oraclecell{100.0}
& \oraclecell{10} & \oraclecell{0.0} \\
\bottomrule
\end{tabular}
\end{adjustbox}
\par\medskip
\centering
\vspace{5mm}
\caption{\textbf{Five-seed selection evaluated with PickScore.}
Each prompt has five candidate seeds. Success means returning the best
seed in the top-one block or one of the two best seeds in the CRC block.
Rank 1 denotes the best seed. Completed counts seeds run to completion.
Steps saved are relative to the Oracle, which completes all five seeds.
Entries report mean $\pm$ sample SD across 1,000 evaluation prompts;
steps-saved SDs are in percentage points. Oracle SDs are shown for
final score only.}
\label{tab:probeselect-pickscore_}
\scriptsize
\setlength{\tabcolsep}{5pt}
\providecommand{\filtermeansd}[2]{\ensuremath{#1\,{\color{gray}\pm #2}}}
\providecommand{\oraclecell}[1]{{\color{gray}#1}}
\begin{adjustbox}{max width=\textwidth}
\begin{tabular}{@{}llrrrrr@{}}
\toprule
Generator & Method & Final score $\uparrow$ & Mean rank $\downarrow$ &
Success (\%) $\uparrow$ & Completed $\downarrow$ & Steps saved (\%) $\uparrow$ \\
\midrule
\multicolumn{7}{@{}l}{\textbf{Top-one selection out of five}} \\
\midrule
\multirow{3}{*}{SDXL Turbo ($1/4$)} & Ours & \filtermeansd{22.7438}{1.1150} & \filtermeansd{2.365}{1.296} & 34.7& 1 & 60 \\
 & Probe-Select & \filtermeansd{22.6039}{1.1171} & \filtermeansd{2.816}{1.396} & 23.3& 1 & 60 \\
 & \oraclecell{Oracle} & \oraclecell{\filtermeansd{23.0463}{1.0788}} & \oraclecell{1.000} & \oraclecell{100.0} & \oraclecell{5} & \oraclecell{0.0} \\
\midrule
\multirow{3}{*}{FLUX Schnell ($1/4$)} & Ours & \filtermeansd{23.0380}{1.0488} & \filtermeansd{1.572}{0.863} & 61.8 & 1 & 60 \\
 & Probe-Select & \filtermeansd{22.6103}{1.1325} & \filtermeansd{2.918}{1.410} & 21.7 & 1& 60 \\
 & \oraclecell{Oracle} & \oraclecell{\filtermeansd{23.1304}{1.0468}} & \oraclecell{1.000} & \oraclecell{100.0} & \oraclecell{5} & \oraclecell{0.0} \\
\midrule
\multirow{3}{*}{SDXL Base ($5/25$)} & Ours & \filtermeansd{22.2810}{1.1406} & \filtermeansd{2.774}{1.397} & 24.5 & 1 & 60 \\
 & Probe-Select & \filtermeansd{22.2610}{1.1470} & \filtermeansd{2.802}{1.393} & 24.2 & 1 & 60\\
 & \oraclecell{Oracle} & \oraclecell{\filtermeansd{22.8258}{1.0581}} & \oraclecell{1.000} & \oraclecell{100.0} & \oraclecell{5} & \oraclecell{0.0} \\
\midrule
\multicolumn{7}{@{}l}{\textbf{CRC selection targeting the top two out of five ($\alpha=0.05$)}} \\
\midrule
\multirow{3}{*}{SDXL Turbo ($1/4$)} & Ours + CRC & \filtermeansd{22.9982}{1.0939} & \filtermeansd{1.255}{0.566} &95.7& \filtermeansd{3.158}{0.818} & \filtermeansd{27.6}{12.28} \\
 & Probe-Select + CRC & \filtermeansd{22.9616}{1.0847} & \filtermeansd{1.330}{0.606} & 95.2 & \filtermeansd{3.537}{0.679} & \filtermeansd{21.9}{10.19} \\
 & \oraclecell{Oracle} & \oraclecell{\filtermeansd{23.0463}{1.0788}} & \oraclecell{1.000} & \oraclecell{100.0} & \oraclecell{5} & \oraclecell{0.0} \\
\midrule
\multirow{3}{*}{FLUX Schnell ($1/4$)} & Ours + CRC & \filtermeansd{23.0966}{1.0496} & \filtermeansd{1.240}{0.573} & 95.4 & \filtermeansd{1.659}{0.770} & \filtermeansd{50.1}{11.55} \\
 & Probe-Select + CRC & \filtermeansd{23.0418}{1.0645} & \filtermeansd{1.329}{0.598} & 94.6 & \filtermeansd{3.519}{0.642} & \filtermeansd{22.2}{9.63} \\
 & \oraclecell{Oracle} & \oraclecell{\filtermeansd{23.1304}{1.0468}} & \oraclecell{1.000} & \oraclecell{100.0} & \oraclecell{5} & \oraclecell{0.0} \\
\midrule
\multirow{3}{*}{SDXL Base ($5/25$)} & Ours + CRC & \filtermeansd{22.7201}{1.0737} & \filtermeansd{1.334}{0.614} & 94.4 & \filtermeansd{3.460}{0.705} & \filtermeansd{10.8}{14.10} \\
 & Probe-Select + CRC & \filtermeansd{22.7299}{1.0739} & \filtermeansd{1.318}{0.613} & 93.9 & \filtermeansd{3.521}{0.650} & \filtermeansd{9.6}{12.99} \\
 & \oraclecell{Oracle} & \oraclecell{\filtermeansd{22.8258}{1.0581}} & \oraclecell{1.000} & \oraclecell{100.0} & \oraclecell{5} & \oraclecell{0.0} \\
\bottomrule
\end{tabular}
\end{adjustbox}
\end{table*}

\section*{Acknowledgments}
The work is supported by the Israel Science Foundation
grant No.~1940/23 and the MOST grant No.~0007091.

\raggedbottom
\bibliographystyle{ieeenat_fullname}
\bibliography{refs}

\clearpage

\clearpage
\onecolumn

\appendix

\section{Clean-image estimation via Tweedie's formula}
\label{app:tweedie}

Let $\mathbf{z}=\mathbf{x}_0+\sigma\boldsymbol{\epsilon}$, where
$\boldsymbol{\epsilon}\sim\mathcal{N}(\mathbf{0},\mathbf{I})$ is
independent of the clean sample $\mathbf{x}_0$ and the text prompt $c$. Tweedie's
formula expresses the posterior mean in terms of the conditional
density $p_\sigma(\mathbf{z}\mid c)$ of the corrupted sample $\mathbf{z}$:
\[
\mathbb{E}[\mathbf{x}_0\mid\mathbf{z},c]
=
\mathbf{z}+\sigma^2\nabla_{\mathbf{z}}
\log p_\sigma(\mathbf{z}\mid c).
\]
Equivalently, $\nabla_{\mathbf{z}}
\log p_\sigma(\mathbf{z}\mid c) = \tfrac{1}{\sigma^2}(\mathbb{E}[\mathbf{x}_0\mid\mathbf{z},c] - \mathbf{z}) = \tfrac{1}{\sigma^2}\mathbb{E}[\mathbf{x}_0 - \mathbf{z}\mid\mathbf{z},c] = -\tfrac{1}{\sigma}\mathbb{E}[\boldsymbol{\epsilon}\mid\mathbf{z},c]$.

For an epsilon-prediction diffusion model and variance preserving formulation, we write
$\mathbf{x}_t=\sqrt{\bar\alpha_t}\,\mathbf{x}_0
+\sqrt{1-\bar\alpha_t}\,\boldsymbol{\epsilon}$.
Setting $\mathbf{z}=\mathbf{x}_t/\sqrt{\bar\alpha_t}$ and
$\sigma_t=\sqrt{(1-\bar\alpha_t)/\bar\alpha_t}$ recovers the additive
Gaussian form above. The network's noise prediction
$\boldsymbol{\epsilon}_\theta(\mathbf{x}_t,t,c)$ approximates the
conditional mean noise $\mathbb{E}[\boldsymbol{\epsilon}\mid\mathbf{x}_t,c]$, so the score is approximated by
$-\boldsymbol{\epsilon}_\theta(\mathbf{x}_t,t,c)/\sigma_t$.
Substituting into Tweedie's formula at the early step $t_0$ gives an approximation of $\mathbb{E}[\mathbf{x}_0\mid\mathbf{z},c]$:
\begin{equation}
\label{eq:early-clean-estimate}
\hat{\mathbf{x}}_0(\mathbf{x}_{t_0};c)
=
\frac{\mathbf{x}_{t_0}
-\sqrt{1-\bar\alpha_{t_0}}\,
 \boldsymbol{\epsilon}_\theta(\mathbf{x}_{t_0},t_0,c)}
{\sqrt{\bar\alpha_{t_0}}}.
\end{equation}
When diffusion takes place in latent space, we decode this clean
latent estimate with the VAE to obtain the early image used for
quality prediction.

\textcolor{black}{A similar connection to Tweedie's formula holds for flow matching.
Consider the linear interpolation
$\mathbf{x}_t=(1-t)\mathbf{x}_0+t\boldsymbol{\epsilon}$,
where $\boldsymbol{\epsilon}\sim\mathcal{N}(\mathbf{0},\mathbf{I})$
is independent of $(\mathbf{x}_0,c)$.
Setting $\mathbf{z}=\mathbf{x}_t/(1-t)$ and
$\sigma_t=t/(1-t)$ recovers the additive Gaussian form above
for $0<t<1$.
The velocity prediction $\mathbf{v}_\theta(\mathbf{x}_t,t,c)$
approximates
$\mathbb{E}[\boldsymbol{\epsilon}-\mathbf{x}_0\mid\mathbf{x}_t,c]$.
Since
$\boldsymbol{\epsilon}
=\mathbf{x}_t+(1-t)(\boldsymbol{\epsilon}-\mathbf{x}_0)$,
the corresponding score is approximated by
\[
\nabla_{\mathbf{z}}\log p_{\sigma_t}(\mathbf{z}\mid c)
\approx
-\frac{\mathbf{x}_t+(1-t)\mathbf{v}_\theta(\mathbf{x}_t,t,c)}
{\sigma_t}.
\]
Substituting into Tweedie's formula gives
\[
\mathbb{E}[\mathbf{x}_0\mid\mathbf{x}_t,c]
\approx
\frac{\mathbf{x}_t}{1-t}
-\frac{t}{1-t}
\left[
\mathbf{x}_t+(1-t)\mathbf{v}_\theta(\mathbf{x}_t,t,c)
\right]
=
\mathbf{x}_t-t\,\mathbf{v}_\theta(\mathbf{x}_t,t,c).
\]
Thus, at the early step $t_0$, the clean-sample estimate is
\begin{equation}
\label{eq:early-clean-estimate-flow}
\hat{\mathbf{x}}_0(\mathbf{x}_{t_0};c)
=
\mathbf{x}_{t_0}
-t_0\,\mathbf{v}_\theta(\mathbf{x}_{t_0},t_0,c).
\end{equation}
For latent-space flow matching, we decode this clean latent estimate
with the VAE to obtain the early image used for quality prediction.}

\section{Additional experimental details}
\label{app:exp_details}

\textbf{Training and evaluation of the selection baselines.}
We retrain both Diffusion Probe \citep{Huang_2026_CVPR} and
Probe-Select \citep{Guo_2026_CVPR} for FLUX Schnell and SDXL Base,
the two T2I models for which pretrained probe checkpoints were
unavailable. We follow each baseline's training procedure and adapt
its probe architecture to the early denoising features of each
generator. As in the ImageReward-based checkpoints released by the
respective authors, we use measured final ImageReward as the sole training target. At evaluation time, each probe ranks candidate seeds by predicted final ImageReward using only early denoising features.
PickScore and CLIPScore are used to evaluate the selected
images. 
For top-one selection, we complete the highest-ranked candidate and report its measured CLIPScore, ImageReward, and PickScore scores. 
These three metrics therefore evaluate the same selected image; the baseline is not retrained or reranked separately for each metric. % 

CRC shortlisting. For the CRC variants, the baseline’s predicted ImageReward scores still determine the candidate ordering. However, we calibrate a separate shortlisting threshold for each evaluation metric using only the development set and that metric’s final-score labels. At evaluation time, we complete the retained candidates and return the one with the highest measured final score under the corresponding metric. Thus, CRC results for different metrics may correspond to different shortlist sizes and returned images. Final scores are used to choose among completed shortlist members, but are not available when constructing the shortlist.

\section{Additional results}
\label{app:results}

\subsection{Early quality prediction -- more results}

\textbf{Raw early-image score versus learned prediction.}
Table~\ref{tab:early-image-ablation} complements the main results in
Table~\ref{tab:early-quality-prediction_} by comparing our learned predictor with
ImageReward applied directly to the early clean image estimate.
Our predictor improves within-prompt rank correlation and reduces RMSE
on all four generators. The largest gain is on SDXL Base, where learning
raises $\rho$ from $0.3074$ to $0.5078$ and reduces RMSE from $2.0712$
to $0.7325$.

\begin{table}[H]
\centering
\caption{\textbf{Learning early quality prediction.}
We compare our predictor with ImageReward applied directly to the early image. Both methods are evaluated against final-image ImageReward on the
same candidates. We report mean within-prompt Spearman correlation
$\rho$ and RMSE.}
\label{tab:early-image-ablation}
\small
\setlength{\tabcolsep}{3pt}
\renewcommand{\arraystretch}{0.95}
\begin{tabular}{@{}llrr@{}}
\toprule
Model & Method & $\rho$ $\uparrow$ & RMSE $\downarrow$ \\
\midrule
\multirow{2}{*}{SDXL Turbo (1/4)}
& Early-image ImageReward & 0.8051 & 0.5127 \\
& Ours & \textbf{0.8173} & \textbf{0.4696} \\
\midrule
\multirow{2}{*}{FLUX Schnell (1/4)}
& Early-image ImageReward & 0.9494 & 0.2215 \\
& Ours & \textbf{0.9509} & \textbf{0.2156} \\
\midrule
\multirow{2}{*}{SDXL Base (5/25)}
& Early-image ImageReward & 0.3074 & 2.0712 \\
& Ours & \textbf{0.5078} & \textbf{0.7325} \\
\midrule
\multirow{2}{*}{FLUX Dev (5/25)}
& Early-image ImageReward & 0.5904 & 1.0669 \\
& Ours & \textbf{0.7209} & \textbf{0.4919} \\
\bottomrule
\end{tabular}
\end{table}

\textbf{Cross-metric early prediction.}
For cross-metric evaluation, we reuse each baseline's early scores
and report their Spearman correlation with the final target metric.
Our predictor achieves higher Spearman correlation than Diffusion Probe and Probe-Select on both PickScore and CLIPScore across all four generators (Table~\ref{tab:early-quality}). These results show that the learned early-image representation supports ranking candidates by final quality across different target metrics.

\begin{table}[H]
\centering
\caption{\textbf{Early prediction of final PickScore and CLIPScore.}
Evaluation uses 1,000 held-out prompts with 10 seeds per prompt.
Spearman correlation is computed across the 10 candidate seeds and then averaged over the 1,000 prompts.}
\label{tab:early-quality}
\small
\setlength{\tabcolsep}{6pt}
\begin{adjustbox}{max width=\linewidth}
\begin{tabular}{@{}llrrrr@{}}
\toprule
& & \multicolumn{1}{c}{PickScore}
  & \multicolumn{1}{c}{CLIPScore} \\
\cmidrule(lr){3-4}\cmidrule(l){5-6}
Model & Method
& $\rho \uparrow$ 
& $\rho \uparrow$ \\
\midrule
\multirow{3}{*}{SDXL Turbo (1/4)}
 & Ours  & \textbf{0.8778}       & \textbf{0.8381} \\
 & Diffusion Probe & 0.1974 & 0.0768 \\
 & Probe-Select    & 0.3869 & 0.3386\\
\midrule
\multirow{3}{*}{FLUX Schnell (1/4)}
 & Ours & \textbf{0.9550}      & \textbf{0.9335} \\
 & Diffusion Probe & 0.1684 & 0.1422 \\
 & Probe-Select    & 0.3684 & 0.3583\\
\midrule
\multirow{2}{*}{SDXL Base (5/25)}
 & Ours  & \textbf{0.7426} & \textbf{0.6914} \\
 & Probe-Select    & 0.3399 &  0.3582 \\
\midrule
\multirow{2}{*}{FLUX Dev (5/25)}
 & Ours            & \textbf{0.8265}   & \textbf{0.7831} \\
 & Diffusion Probe & -0.0122 & 0.0122\\
\bottomrule
\end{tabular}
\end{adjustbox}
\end{table}
\subsection{Filtering generations across prompts -- more results}

\textbf{Quality threshold.}
Lowering $\tau$ to the 25th or 50th percentile makes more generations good (\cref{tab:filtering-quality-percentile_}). At $r=0.15$, moving $\tau$ from the 25th to the 50th and 75th percentiles reduces the kept fraction from 84.1\% to 46.8\% and 15.8\%, while savings per good output rise from 9.5\% to 26.4\% and 33.5\%. Test success stays above 99\% at both lower thresholds.

\begin{table}[H]
\centering
\caption{\textbf{Effect of the quality threshold on filtering.}
SDXL Turbo (1/4) with PickScore, with $\tau$ at the 25th or 50th
percentile of final scores on $\mathcal{D}_{\mathrm{tune}}$
(the 75th percentile is in \cref{tab:filtering-main_}).
Test success is reported as a percentage. The other metrics are
reported as mean $\pm$ sample SD over 1,000 repetitions,
with SD in percentage points.}
\label{tab:filtering-quality-percentile_}
\small
\setlength{\tabcolsep}{3pt}
\providecommand{\filtermeansd}[2]{% 
  \ensuremath{#1\,{\color{gray}\pm #2}}}
\begin{adjustbox}{max width=\columnwidth}
\begin{tabular}{@{}llrr@{}}
\toprule
Percentile & Metric (\%) & $r=0.15$ & $r=0.20$ \\
\midrule
\multirow{4}{*}{25th}
 & Test success  & 99.60 & 99.50 \\
 & Kept          & \filtermeansd{84.14}{1.71}
                 & \filtermeansd{90.93}{1.74} \\
 & Bad/kept      & \filtermeansd{13.22}{0.67}
                 & \filtermeansd{18.20}{0.81} \\
 & NFE reduction & \filtermeansd{9.49}{0.90}
                 & \filtermeansd{6.01}{1.08} \\
\midrule
\multirow{4}{*}{50th}
 & Test success  & 99.30 & 99.80 \\
 & Kept          & \filtermeansd{46.78}{1.82}
                 & \filtermeansd{53.50}{2.04} \\
 & Bad/kept      & \filtermeansd{12.69}{0.88}
                 & \filtermeansd{17.54}{1.05} \\
 & NFE reduction & \filtermeansd{26.37}{0.89}
                 & \filtermeansd{26.12}{0.96} \\
\bottomrule
\end{tabular}
\end{adjustbox}
\end{table}

\textbf{Effect of preview length on FLUX Dev filtering.}
The preview length $t_0$ determines how much computation we spend on
each candidate before deciding whether to complete it. A longer preview
may improve quality prediction, but its cost is paid for every candidate.
We vary $t_0\in\{3,10,15\}$ while
holding the final generation budget at 50 steps. We train a separate
ImageReward predictor for each preview length and use the same prompt--seed pairs and evaluation splits.
Table~\ref{tab:flux-dev-preview-length} reports how the preview length
affects retention, reliability, and denoising cost per good image.

\begin{table}[H]
\centering
\caption{\textbf{Effect of preview length on FLUX Dev filtering with
ImageReward at target risk $r=0.20$.}
We use the same 1,000 evaluation splits and define good images using the
75th percentile of final ImageReward on each tuning split. Test success
and test averages include evaluated fallbacks. NFE reduction is measured
per good image relative to completing every candidate. The cost includes
$t_0$ preview steps per candidate and a full 50-step restart for each retained candidate.}
\label{tab:flux-dev-preview-length}
\small
\setlength{\tabcolsep}{4pt}
\begin{tabular}{@{}lrrrrr@{}}
\toprule
Step & Kept & Bad/kept & Test success & NFE reduction \\
        & (\%) & (\%) & (\%) & (\%) \\
\midrule
3/50  & 11.20 & 15.70 & 98.5 & 53.55 \\
10/50 & 17.50 & 16.42  & 98.7 & 36.32 \\
15/50 & 13.69 & 16.80 & 95.5 & -31.99 \\
\bottomrule
\end{tabular}
\end{table}

\textbf{Size of the calibration set.} 
In Table~\ref{tab:filtering-selection-size} we present results for
varied $|\mathcal{D}_{\mathrm{cal}}|$ for SDXL Turbo with PickScore. With 1,000 calibration generations, the Clopper--Pearson bounds are wide, so only very selective cutoffs pass: the filters keep about 8\% of generations and mean savings are negative. With 3,000 generations, mean savings reach 30.4\% at $r=0.15$ and 37.4\% at $r=0.20$. Beyond our default of 5,000, gains are small: doubling to 10,000 adds 1.3 and 0.6 percentage points, respectively.

\begin{table}[H]
\centering
\caption{\textbf{Effect of calibration-set size on filtering.}
We use SDXL Turbo with PickScore and run 1,000 attempts per setting with different calibration set sizes.
We report how calibration-set size affects test success, the fraction of candidates retained, and denoising cost.}
\label{tab:filtering-selection-size}

\small
\setlength{\tabcolsep}{5pt}
\providecommand{\filtermeansd}[2]{\ensuremath{#1\,{\color{gray}\pm #2}}}

\begin{adjustbox}{max width=\textwidth}
\begin{tabular}{@{}rrrrrrc@{}}
\toprule
Calibration-set size & Target $r$ & Test success (\%) &
Kept (\%) & Bad/kept (\%) &
\shortstack{NFE reduction\\per good image (\%)} \\
\midrule
1,000 & 0.15 & 100.00 & \filtermeansd{7.55}{4.54} & \filtermeansd{4.25}{3.41} & \filtermeansd{-61.76}{105.57} \\
      & 0.20 & 100.00 & \filtermeansd{9.01}{5.19} & \filtermeansd{5.58}{4.10} & \filtermeansd{-56.04}{120.17} \\
\midrule
3,000 & 0.15 &  98.10 & \filtermeansd{14.92}{2.01} & \filtermeansd{10.66}{2.09} & \filtermeansd{30.42}{22.89} \\
      & 0.20  & 98.80 & \filtermeansd{18.79}{2.52} & \filtermeansd{15.07}{2.66} & \filtermeansd{37.44}{19.67} \\
\midrule
5,000 & 0.15 & 98.10 & \filtermeansd{15.77}{1.62} & \filtermeansd{11.59}{1.65} & \filtermeansd{33.49}{2.43} \\
      & 0.20 & 98.60 & \filtermeansd{20.00}{1.67} & \filtermeansd{16.44}{1.64} & \filtermeansd{39.84}{1.42} \\
\midrule
7,000 & 0.15 & 97.80 & \filtermeansd{16.14}{1.52} & \filtermeansd{12.01}{1.48} & \filtermeansd{34.25}{1.97} \\
      & 0.20  & 98.60 & \filtermeansd{20.32}{1.56} & \filtermeansd{16.83}{1.46} & \filtermeansd{40.19}{1.06} \\
\midrule
10,000 & 0.15  & 97.60 & \filtermeansd{16.41}{1.46} & \filtermeansd{12.32}{1.40} & \filtermeansd{34.79}{1.73} \\
       & 0.20  & 97.80 & \filtermeansd{20.57}{1.48} & \filtermeansd{17.18}{1.36} & \filtermeansd{40.42}{0.97} \\
\bottomrule
\end{tabular}
\end{adjustbox}
\end{table}

\providecommand{\filtermeansd}[2]{\ensuremath{#1\,{\color{gray}\pm #2}}}

\textbf{Diffusion Probe scores for filtering.}
We apply our fixed-sequence filtering procedure to the predicted
ImageReward scores from the retrained Diffusion Probe adaptations.
On SDXL Turbo, FLUX Schnell and FLUX DEV, no cutoff passed selection in any of
the 1,000 repetitions at either the 15\% or 20\% risk target.  The evaluated fallbacks
retained 4.44\% , 4.88\%  and 4.62\% of test candidates on average, respectively.
The mean bad-among-kept rates across splits were 56.22\%, 52.70\% and 53.21\%,
and no held-out split met either target. This experiment evaluates filtering across prompts; the original Diffusion Probe seed-selection
task ranks candidates within a prompt.

\textbf{Limitations at stricter risk targets.}
Table~\ref{tab:filtering-risk-010} shows that filtering at $r=0.10$
achieves test success rates of $98.20$--$99.60\%$, but computational
savings depend on the generator and quality metric.
For ImageReward, SDXL Turbo and FLUX Dev retain only $8.11\%$ and
$7.56\%$ of candidates, respectively, and have negative mean NFE
reductions with large variability across splits.
Thus, strict risk control does not necessarily reduce the
computational cost of obtaining a good image.
FLUX Schnell achieves approximately $47\%$ mean NFE reduction for
both metrics, highlighting that the efficiency benefit depends on
the underlying setting.

\begin{table}[H]
\centering
\caption{\textbf{Filtering at risk target $r=0.10$.}
Each setting is evaluated over 1,000 repeated splits, each comprising 2,000 tuning, 5,000 calibration, and 13,000 test examples. Results include all evaluated cutoffs, including fallbacks, and are reported as mean \(\pm\) sample standard deviation.}
\label{tab:filtering-risk-010}
\small
\setlength{\tabcolsep}{5pt}
\begin{adjustbox}{max width=\textwidth}
\begin{tabular}{@{}llrrrr@{}}
\toprule
Generator & Metric & Test success (\%) & Kept (\%) &
Bad/kept (\%) & NFE reduction (\%) \\
\midrule
\multirow{3}{*}{SDXL Turbo (1/4)}
 & ImageReward & 99.30 & \filtermeansd{8.11}{2.76}
               & \filtermeansd{6.35}{2.04}  & \filtermeansd{-30.17}{93.54} \\
 & PickScore   & 99.40 & \filtermeansd{11.29}{1.43}
               & \filtermeansd{6.74}{1.39}  & \filtermeansd{19.00}{18.04} \\
\midrule
\multirow{3}{*}{FLUX Dev (10/50)}
 & ImageReward & 98.20 & \filtermeansd{7.56}{2.32}
               & \filtermeansd{6.42}{2.14}   & \filtermeansd{-13.94}{67.82} \\
 & PickScore   & 99.20  & \filtermeansd{11.13}{1.61}
               & \filtermeansd{6.75}{1.35}   & \filtermeansd{24.22}{5.99} \\
\midrule
\multirow{3}{*}{FLUX Schnell (1/4)}
 & ImageReward & 98.90 & \filtermeansd{20.99}{1.39}
               & \filtermeansd{7.44}{1.05}   & \filtermeansd{47.44}{0.86} \\
 & PickScore   & 99.60  & \filtermeansd{20.81}{1.53}
               & \filtermeansd{7.41}{1.02}   & \filtermeansd{47.15}{0.84} \\
\bottomrule
\end{tabular}
\end{adjustbox}
\end{table}

\textbf{Filtering with CLIPSCore}
With CLIPScore, test success ranges from $96.10\%$ to $99.00\%$ across
generators and risk targets, and all three generators retain more
candidates as $r$ increases.
At $r=0.10$, FLUX Schnell reduces NFE by $42.63\%$ on average,
while SDXL Turbo and FLUX Dev incur higher mean denoising costs, as we can see in  Table~\ref{tab:filtering-clip}.

\begin{table}[H]
\centering
\caption{\textbf{Filtering evaluated with CLIPScore.}
Each setting is evaluated over 1,000 repeated splits, each comprising 2,000 calibration, 5,000 selection, and 13,000 test examples. Results include all evaluated cutoffs, including fallbacks, and are reported as mean \(\pm\) sample standard deviation}
\label{tab:filtering-clip}

\small
\setlength{\tabcolsep}{5pt}
\providecommand{\filtermeansd}[2]{\ensuremath{#1\,{\color{gray}\pm #2}}}

\begin{adjustbox}{max width=\textwidth}
\begin{tabular}{@{}lrrrrr@{}}
\toprule
Generator & Target $r$ & Test success (\%) & Kept (\%) &
Bad/kept (\%) & NFE reduction (\%) \\
\midrule
\multirow{3}{*}{SDXL Turbo (1/4)}
 & 0.10 & 96.10 & \filtermeansd{6.90}{2.43}
 & \filtermeansd{6.64}{2.21} & \filtermeansd{-40.26}{80.86} \\
 & 0.15& 98.90 & \filtermeansd{11.86}{1.78}
 & \filtermeansd{11.31}{1.74} & \filtermeansd{18.27}{8.42} \\
 & 0.20 &98.60 & \filtermeansd{16.37}{1.65}
 & \filtermeansd{16.13}{1.73} & \filtermeansd{31.80}{2.49} \\
\midrule
\multirow{3}{*}{FLUX Dev (10/50)}
 & 0.10 & 98.60 & \filtermeansd{6.64}{2.68}
 & \filtermeansd{6.18}{1.96} & \filtermeansd{-34.30}{80.70} \\
 & 0.15 & 99.00 & \filtermeansd{12.22}{1.98}
 & \filtermeansd{11.01}{2.01} & \filtermeansd{22.79}{29.06} \\
 & 0.20 & 98.80 & \filtermeansd{16.70}{1.62}
 & \filtermeansd{16.22}{1.79} & \filtermeansd{34.05}{2.20} \\
\midrule
\multirow{3}{*}{FLUX Schnell (1/4)}
 & 0.10 & 99.00 & \filtermeansd{18.25}{1.36}
 & \filtermeansd{7.34}{1.08} & \filtermeansd{42.63}{1.35} \\
 & 0.15 & 98.60 & \filtermeansd{22.17}{1.36}
 & \filtermeansd{11.89}{1.30} & \filtermeansd{46.63}{0.79} \\
 & 0.20 & 99.00 & \filtermeansd{25.39}{1.41}
 & \filtermeansd{16.77}{1.44} & \filtermeansd{47.81}{0.84} \\
\bottomrule
\end{tabular}
\end{adjustbox}
\end{table}

\begin{table}[H]
\centering
\caption{\textbf{Wall-clock comparison for PickScore filtering with r=0.2.}
Each method runs until it produces 250 images with final PickScore
above the quality threshold. Bad/kept reports the count and percentage
of completed images at or below that threshold. Native completes every
candidate it tries. Denoising steps include previews and any restarts.
Step and time savings are measured relative to Native for each
generator. Negative savings indicate higher cost for Ours.}
\label{tab:filtering-wall-clock}
\small
\setlength{\tabcolsep}{4pt}
\begin{adjustbox}{max width=\textwidth}
\begin{tabular}{@{}llrrrrrrr@{}}
\toprule
Generator & Method & Tried & Completed & Bad/kept (\%) &
Denoising steps & Steps saved (\%) & Time (s) & Time saved (\%) \\
\midrule
SDXL Turbo (1/4) & Ours & 1,650 & 282 & 32/282 (11.35) & 2,496 & 36.20 & 262.95 & 14.65 \\
 & Native & 978 & 978 & 728/978 (74.44) & 3,912 & \textemdash & 301.46 & \textemdash \\
\midrule
FLUX Schnell (1/4) & Ours & 1,138 & 273 & 23/273 (8.42) & 1,957 & 47.56 & 1,517.02 & 39.90 \\
 & Native & 933 & 933 & 683/933 (73.20) & 3,732 & \textemdash & 2,524.05 & \textemdash \\
\midrule
FLUX Dev (10/50) & Ours & 1,525 & 297 & 47/297 (15.82) & 30,100 & 33.33 & 19,789.78 & 36.49 \\
 & Native & 903 & 903 & 653/903 (72.31) & 45,150 & \textemdash & 31,162.26 & \textemdash \\
\bottomrule
\end{tabular}
\end{adjustbox}
\end{table}

\FloatBarrier
\subsection{Seed selection with a prompt -- more results}
We extend the seed-selection evaluation to additional quality metrics
and candidate pool sizes. Table~\ref{tab:selection-clip-five}
reports CLIPScore results for five candidates per prompt and compares with Probe-Select, and Table~\ref{tab:selection-clip-ten}  reports CLIPScore results for
ten candidates per prompt and compares with Diffusion Probe. % 
Table~\ref{tab:selection-pickscore} reports ten-candidate results with
PickScore and compares with Diffusion Probe, and Table~\ref{tab:probeselect-imagereward} reports five-candidate
results with ImageReward and compares with Probe-Select.

\begin{table}[H]
\centering
\caption{\textbf{Five-seed selection evaluated with CLIPScore.}
Each prompt has five candidate seeds. Success means returning a
highest-scoring seed in the top-one block or a top-two seed in the
CRC block. Rank 1 denotes the best seed within the prompt's pool.
Completed is the number of seeds run to completion. Steps saved are
relative to completing every seed. Entries report mean $\pm$ sample SD
across evaluation prompts, with SDs in percentage points for success
and steps saved. Only final score has an SD in the Oracle rows.}
\label{tab:selection-clip-five}
\small
\setlength{\tabcolsep}{5pt}
\providecommand{\filtermeansd}[2]{\ensuremath{#1\,{\color{gray}\pm #2}}}
\providecommand{\oraclecell}[1]{{\color{gray}#1}}
\begin{adjustbox}{max width=\textwidth}
\begin{tabular}{@{}llrrrrr@{}}
\toprule
Generator & Method & Final score $\uparrow$ & Mean rank $\downarrow$ &
Success (\%) & Completed & Steps saved (\%) \\
\midrule
\multicolumn{7}{@{}l}{\textbf{Top-one selection out of five}} \\
\midrule
\multirow{3}{*}{SDXL Turbo ($1/4$)} & Ours & \filtermeansd{32.2433}{2.8305} & \filtermeansd{2.428}{1.323} & 32.6 & 1 & 60\\
 & Probe-Select & \filtermeansd{31.7634}{2.8436} & \filtermeansd{3.012}{1.406} & 20.0 & 1 & 60 \\
 & \oraclecell{Oracle} & \oraclecell{\filtermeansd{33.1933}{2.7168}} & \oraclecell{1.000} & \oraclecell{100.0} & \oraclecell{5} & \oraclecell{0.0} \\
\midrule
\multirow{3}{*}{FLUX Schnell ($1/4$)} & Ours & \filtermeansd{32.6554}{2.8719} & \filtermeansd{1.663}{0.969} & 59.3 & 1 & 60 \\
 & Probe-Select & \filtermeansd{31.4998}{3.0086} & \filtermeansd{2.943}{1.366} & 19.4 & 1 & 60 \\
 & \oraclecell{Oracle} & \oraclecell{\filtermeansd{33.0103}{2.8412}} & \oraclecell{1.000} & \oraclecell{100.0} & \oraclecell{5} & \oraclecell{0.0} \\
\midrule
\multirow{3}{*}{SDXL Base ($5/25$)} & Ours & \filtermeansd{31.8408}{2.8506} & \filtermeansd{2.893}{1.427} & 22.7 & 1 & 60\\
 & Probe-Select & \filtermeansd{31.7698}{2.8116} & \filtermeansd{3.003}{1.402} &19.4& 1 & 60 \\
 & \oraclecell{Oracle} & \oraclecell{\filtermeansd{33.3752}{2.6715}} & \oraclecell{1.000} & \oraclecell{100.0} & \oraclecell{5} & \oraclecell{0.0} \\
\midrule
\multicolumn{7}{@{}l}{\textbf{CRC selection targeting the top two out of five ($\alpha=0.05$)}} \\
\midrule
\multirow{3}{*}{SDXL Turbo ($1/4$)} & Ours + CRC & \filtermeansd{33.0111}{2.7142} & \filtermeansd{1.271}{0.560} & 95.4 & \filtermeansd{3.301}{0.788} & \filtermeansd{25.5}{11.82} \\
 & Probe-Select + CRC & \filtermeansd{32.9402}{2.7491} & \filtermeansd{1.348}{0.601} & 95.2 & \filtermeansd{3.639}{0.594} & \filtermeansd{20.4}{8.91} \\
 & \oraclecell{Oracle} & \oraclecell{\filtermeansd{33.1933}{2.7168}} & \oraclecell{1.000} & \oraclecell{100.0} & \oraclecell{5} & \oraclecell{0.0} \\
\midrule
\multirow{3}{*}{FLUX Schnell ($1/4$)} & Ours + CRC & \filtermeansd{32.8898}{2.8561} & \filtermeansd{1.263}{0.625} & 94.3 & \filtermeansd{1.910}{0.847} & \filtermeansd{46.4}{12.70} \\
 & Probe-Select + CRC & \filtermeansd{32.7038}{2.8909} & \filtermeansd{1.358}{0.595} & 94.7 & \filtermeansd{3.552}{0.621} & \filtermeansd{21.7}{9.32} \\
 & \oraclecell{Oracle} & \oraclecell{\filtermeansd{33.0103}{2.8412}} & \oraclecell{1.000} & \oraclecell{100.0} & \oraclecell{5} & \oraclecell{0.0} \\
\midrule
\multirow{3}{*}{SDXL Base ($5/25$)} & Ours + CRC & \filtermeansd{33.0657}{2.6902} & \filtermeansd{1.354}{0.629} & 94.1 & \filtermeansd{3.410}{0.735} & \filtermeansd{11.8}{14.70} \\
 & Probe-Select + CRC & \filtermeansd{33.0524}{2.7077} & \filtermeansd{1.346}{0.578} & 95.7 & \filtermeansd{3.615}{0.587} & \filtermeansd{7.7}{11.75} \\
 & \oraclecell{Oracle} & \oraclecell{\filtermeansd{33.3752}{2.6715}} & \oraclecell{1.000} & \oraclecell{100.0} & \oraclecell{5} & \oraclecell{0.0} \\
\bottomrule
\end{tabular}
\end{adjustbox}
\end{table}

\begin{figure*}[t]
    \centering
    \includegraphics[width=\textwidth]{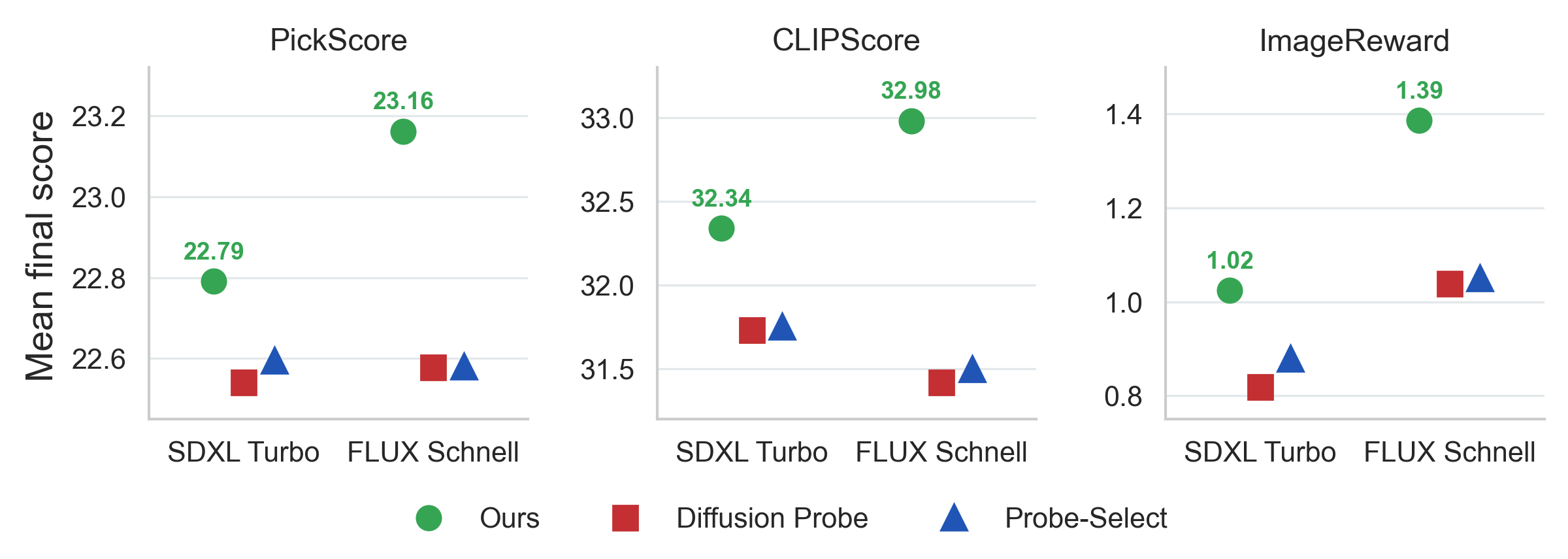}
    \caption{\textbf{Final image quality after top-one seed selection.}
  For each prompt, Ours, Diffusion Probe, and Probe-Select each select
 one image from the same pool of ten candidates. We report the mean final score of the selected images across prompts for SDXL Turbo and FLUX Schnell. Each panel uses the native scale of its metric, with
    higher scores indicating better quality. Our method achieves the
    highest mean final score across all three metrics for both generators.}
    \label{fig:selection-final-scores}
\end{figure*}

\begin{table}[H]
\centering
\caption{\textbf{Ten-seed selection evaluated with CLIPScore.}
Each prompt has ten candidate seeds. Success means returning a
highest-scoring seed in the top-one block or a top-three seed in the
CRC block. Rank 1 denotes the best seed within the prompt's pool.
Completed is the number of seeds run to completion. Steps saved are
relative to completing every seed. Entries report mean $\pm$ sample SD
across evaluation prompts, with SDs in percentage points for success
and steps saved. Only final score has an SD in the Oracle rows.}
\label{tab:selection-clip-ten}
\small
\setlength{\tabcolsep}{5pt}
\providecommand{\filtermeansd}[2]{\ensuremath{#1\,{\color{gray}\pm #2}}}
\providecommand{\oraclecell}[1]{{\color{gray}#1}}
\begin{adjustbox}{max width=\textwidth}
\begin{tabular}{@{}llrrrrr@{}}
\toprule
Generator & Method & Final score $\uparrow$ & Mean rank $\downarrow$ &
Success (\%) & Completed & Steps saved (\%) \\
\midrule
\multicolumn{7}{@{}l}{\textbf{Top-one selection out of ten}} \\
\midrule
\multirow{3}{*}{SDXL Turbo ($1/4$)} & Ours & \filtermeansd{32.3383}{2.8392} & \filtermeansd{4.150}{2.749} & 20.3 &1 & 67.5 \\
 & Diffusion Probe & \filtermeansd{31.7318}{2.8786} & \filtermeansd{5.567}{2.920} & 9.9 &1 & 67.5\\
 & \oraclecell{Oracle} & \oraclecell{\filtermeansd{33.6182}{2.7363}} & \oraclecell{1.000} & \oraclecell{100.0} & \oraclecell{10} & \oraclecell{0.0} \\
\midrule
\multirow{3}{*}{FLUX Schnell ($1/4$)} & Ours & \filtermeansd{32.9807}{2.8276} & \filtermeansd{2.296}{1.715} & 45.8& 1 & 67.5 \\
 & Diffusion Probe & \filtermeansd{31.4187}{3.0349} & \filtermeansd{5.565}{2.982} & 11.5& 1 & 67.5 \\
 & \oraclecell{Oracle} & \oraclecell{\filtermeansd{33.4800}{2.7758}} & \oraclecell{1.000} & \oraclecell{100.0} & \oraclecell{10} & \oraclecell{0.0} \\
\midrule
\multirow{3}{*}{FLUX Dev ($5/25$)} & Ours & \filtermeansd{31.2849}{3.0038} & \filtermeansd{4.931}{2.856} & 15.9& 1 & 70 \\
 & Diffusion Probe & \filtermeansd{31.0477}{3.1083} & \filtermeansd{5.436}{2.917} & 11.9 & 1 & 62.5 \\
 & \oraclecell{Oracle} & \oraclecell{\filtermeansd{32.9429}{2.8184}} & \oraclecell{1.000} & \oraclecell{100.0} & \oraclecell{10} & \oraclecell{0.0} \\
\midrule
\multicolumn{7}{@{}l}{\textbf{CRC selection targeting the top three out of ten ($\alpha=0.05$)}} \\
\midrule
\multirow{3}{*}{SDXL Turbo ($1/4$)} & Ours + CRC & \filtermeansd{33.3351}{2.7717} & \filtermeansd{1.600}{1.100} &94.1 & \filtermeansd{4.954}{1.781} & \filtermeansd{37.8}{13.36} \\
 & Diffusion Probe + CRC & \filtermeansd{33.3191}{2.7566} & \filtermeansd{1.548}{0.922} & 95.5 & \filtermeansd{6.553}{1.550} & \filtermeansd{25.9}{11.63} \\
 & \oraclecell{Oracle} & \oraclecell{\filtermeansd{33.6182}{2.7363}} & \oraclecell{1.000} & \oraclecell{100.0} & \oraclecell{10} & \oraclecell{0.0} \\
\midrule
\multirow{3}{*}{FLUX Schnell ($1/4$)} & Ours + CRC & \filtermeansd{33.3104}{2.7935} & \filtermeansd{1.436}{0.987} & 94.9 & \filtermeansd{2.383}{1.243} & \filtermeansd{57.1}{9.32} \\
 & Diffusion Probe + CRC & \filtermeansd{33.1141}{2.8387} & \filtermeansd{1.656}{1.171} & 92.1 & \filtermeansd{6.374}{1.676} & \filtermeansd{27.2}{12.57} \\
 & \oraclecell{Oracle} & \oraclecell{\filtermeansd{33.4800}{2.7758}} & \oraclecell{1.000} & \oraclecell{100.0} & \oraclecell{10} & \oraclecell{0.0} \\
\midrule
\multirow{2}{*}{FLUX Dev ($5/25$)} & Ours + CRC & \filtermeansd{32.6655}{2.8232} & \filtermeansd{1.498}{0.962} & 96.0 & \filtermeansd{5.984}{1.744} & \filtermeansd{20.2}{17.44} \\
 & \oraclecell{Oracle} & \oraclecell{\filtermeansd{32.9429}{2.8184}} & \oraclecell{1.000} & \oraclecell{100.0} & \oraclecell{10} & \oraclecell{0.0} \\
\bottomrule
\end{tabular}
\end{adjustbox}
\end{table}

\begin{table*}[t]
\centering
\caption{\textbf{Ten-Seed selection evaluated with PickScore.}
Each prompt has ten candidate seeds. Success means returning a
highest-scoring seed in the top-one block and a seed among the three
highest-scoring in the CRC block. Rank 1 is the best rank within a prompt.
Means and sample standard deviations are computed across 1,000 evaluation
prompts. Success and steps-saved SDs are in percentage points.
The Oracle completes all ten seeds and reports an SD only for final score.}
\label{tab:selection-pickscore}
\small
\setlength{\tabcolsep}{5pt}
\providecommand{\filtermeansd}[2]{\ensuremath{#1\,{\color{gray}\pm #2}}}
\providecommand{\oraclecell}[1]{{\color{gray}#1}}
\begin{adjustbox}{max width=\textwidth}
\begin{tabular}{@{}llrrrrr@{}}
\toprule
Generator & Method & Final score $\uparrow$ & Mean rank $\downarrow$ &
Success (\%) & Selected subset size $\downarrow$ & Steps saved (\%) \\
\midrule
\multicolumn{7}{@{}l}{\textbf{Top-one selection out of ten}} \\
\midrule
\multirow{3}{*}{SDXL Turbo ($1/4$)} & Ours & \filtermeansd{22.7914}{1.1114} & \filtermeansd{3.993}{2.679} & 23.2 & 1 & 67.5\\
 & Diffusion Probe & \filtermeansd{22.5405}{1.1315} & \filtermeansd{5.530}{2.877} & 9.7 & 1 & 67.5 \\
 & \oraclecell{Oracle} & \oraclecell{\filtermeansd{23.1950}{1.0671}} & \oraclecell{1.000} & \oraclecell{100.0} & \oraclecell{10} & \oraclecell{0.0} \\
\midrule
\multirow{3}{*}{FLUX Schnell ($1/4$)} & Ours & \filtermeansd{23.1614}{1.0535} & \filtermeansd{2.084}{1.550} & 50.3 & 1 & 67.5\\
 & Diffusion Probe & \filtermeansd{22.5788}{1.1263} & \filtermeansd{5.504}{2.911} & 11.1 & 1 & 67.5 \\
 & \oraclecell{Oracle} & \oraclecell{\filtermeansd{23.2901}{1.0480}} & \oraclecell{1.000} & \oraclecell{100.0} & \oraclecell{10} & \oraclecell{0.0} \\
\midrule
\multirow{3}{*}{FLUX Dev ($5/25$)} & Ours & \filtermeansd{23.0849}{1.1483} & \filtermeansd{4.767}{2.769} & 13.1 &1 & 70 \\
 & Diffusion Probe & \filtermeansd{22.9633}{1.1612} & \filtermeansd{5.436}{2.857} & 9.5 & 1 & 62.5 \\
 & \oraclecell{Oracle} & \oraclecell{\filtermeansd{23.6144}{1.0917}} & \oraclecell{1.000} & \oraclecell{100.0} & \oraclecell{10} & \oraclecell{0.0} \\
\midrule
\multicolumn{7}{@{}l}{\textbf{CRC selection targeting the top three out of ten}
 ($\alpha=0.05$)} \\
\midrule
\multirow{3}{*}{SDXL Turbo ($1/4$)} & Ours + CRC & \filtermeansd{23.1187}{1.0783} & \filtermeansd{1.531}{1.049} &94.9 & \filtermeansd{4.793}{1.810} & \filtermeansd{39.1}{13.58} \\
 & Diffusion Probe + CRC & \filtermeansd{23.0984}{1.0629} & \filtermeansd{1.556}{0.981} & 95.2 & \filtermeansd{6.650}{1.520} & \filtermeansd{25.1}{11.40} \\
 & \oraclecell{Oracle} & \oraclecell{\filtermeansd{23.1950}{1.0671}} & \oraclecell{1.000} & \oraclecell{100.0} & \oraclecell{10} & \oraclecell{0.0} \\
\midrule
\multirow{3}{*}{FLUX Schnell ($1/4$)} & Ours + CRC & \filtermeansd{23.2319}{1.0547} & \filtermeansd{1.488}{1.078} & 94.0 & \filtermeansd{1.903}{0.998} & \filtermeansd{60.7}{7.49} \\
 & Diffusion Probe + CRC & \filtermeansd{23.1617}{1.0613} & \filtermeansd{1.704}{1.151} & 92.7 & \filtermeansd{5.849}{1.783} & \filtermeansd{31.1}{13.37} \\
 & \oraclecell{Oracle} & \oraclecell{\filtermeansd{23.2901}{1.0480}} & \oraclecell{1.000} & \oraclecell{100.0} & \oraclecell{10} & \oraclecell{0.0} \\
\midrule
\multirow{2}{*}{FLUX Dev ($5/25$)} & Ours + CRC & \filtermeansd{23.5134}{1.1025} & \filtermeansd{1.595}{1.032} & 94.1 & \filtermeansd{5.973}{1.728} & \filtermeansd{20.3}{17.28} \\
 & \oraclecell{Oracle} & \oraclecell{\filtermeansd{23.6144}{1.0917}} & \oraclecell{1.000} & \oraclecell{100.0} & \oraclecell{10} & \oraclecell{0.0} \\
\bottomrule
\end{tabular}
\end{adjustbox}
\end{table*}

\begin{table*}[t]
\centering
\caption{\textbf{Five-seed selection evaluated with ImageReward.}
Each prompt has five candidate seeds. Success means returning the best
seed in the top-one block or one of the two best seeds in the CRC block.
Rank 1 denotes the best seed. Completed counts seeds run to completion.
Steps saved are relative to the Oracle, which completes all five seeds.
Entries report mean $\pm$ sample SD across prompts. Success and
steps-saved SDs are in percentage points. Oracle SDs are shown for
final score only.}
\label{tab:probeselect-imagereward}
\small
\setlength{\tabcolsep}{5pt}
\providecommand{\filtermeansd}[2]{\ensuremath{#1\,{\color{gray}\pm #2}}}
\providecommand{\oraclecell}[1]{{\color{gray}#1}}
\begin{adjustbox}{max width=\textwidth}
\begin{tabular}{@{}llrrrrr@{}}
\toprule
Generator & Method & Final score $\uparrow$ & Mean rank $\downarrow$ &
Success (\%) & Completed & Steps saved (\%) \\
\midrule
\multicolumn{7}{@{}l}{\textbf{Top-one selection out of five}} \\
\midrule
\multirow{3}{*}{SDXL Turbo ($1/4$)} & Ours & \filtermeansd{1.0074}{0.6804} & \filtermeansd{2.356}{1.274} & 33.3 & 1 & 60 \\
 & Probe-Select & \filtermeansd{0.8828}{0.7363} & \filtermeansd{2.831}{1.416}& 24.2 & 1 & 60 \\
 & \oraclecell{Oracle} & \oraclecell{\filtermeansd{1.2221}{0.5612}} & \oraclecell{1.000} & \oraclecell{100.0} & \oraclecell{5} & \oraclecell{0.0} \\
\midrule
\multirow{3}{*}{FLUX Schnell ($1/4$)} & Ours & \filtermeansd{1.3190}{0.5040} & \filtermeansd{1.557}{0.900} & 64.5 & 1 & 60 \\
 & Probe-Select & \filtermeansd{1.0409}{0.6808} & \filtermeansd{2.885}{1.416} & 21.4 & 1 & 60 \\
 & \oraclecell{Oracle} & \oraclecell{\filtermeansd{1.3690}{0.4732}} & \oraclecell{1.000} & \oraclecell{100.0} & \oraclecell{5} & \oraclecell{0.0} \\
\midrule
\multirow{3}{*}{SDXL Base ($5/25$)} & Ours & \filtermeansd{0.7295}{0.8124} & \filtermeansd{2.800}{1.394} & 23.3 & 1 & 60 \\
 & Probe-Select & \filtermeansd{0.6986}{0.8226} & \filtermeansd{2.869}{1.438} & 22.7 & 1 & 60 \\
 & \oraclecell{Oracle} & \oraclecell{\filtermeansd{1.1723}{0.5667}} & \oraclecell{1.000} & \oraclecell{100.0} & \oraclecell{5} & \oraclecell{0.0} \\
\midrule
\multicolumn{7}{@{}l}{\textbf{CRC selection targeting the top two out of five ($\alpha=0.05$)}} \\
\midrule
\multirow{3}{*}{SDXL Turbo ($1/4$)} & Ours + CRC & \filtermeansd{1.1684}{0.6057} & \filtermeansd{1.343}{0.680} & 93.2 & \filtermeansd{2.891}{0.891} & \filtermeansd{31.6}{13.37} \\
 & Probe-Select + CRC & \filtermeansd{1.1691}{0.5997} & \filtermeansd{1.301}{0.556} & 96.5 & \filtermeansd{3.617}{0.617} & \filtermeansd{20.7}{9.26} \\
 & \oraclecell{Oracle} & \oraclecell{\filtermeansd{1.2221}{0.5612}} & \oraclecell{1.000} & \oraclecell{100.0} & \oraclecell{5} & \oraclecell{0.0} \\
\midrule
\multirow{3}{*}{FLUX Schnell ($1/4$)} & Ours + CRC & \filtermeansd{1.3486}{0.4894} & \filtermeansd{1.218}{0.601} & 96.0 & \filtermeansd{1.886}{0.902} & \filtermeansd{46.7}{13.53} \\
 & Probe-Select + CRC & \filtermeansd{1.3262}{0.5102} & \filtermeansd{1.297}{0.558} & 95.7& \filtermeansd{3.566}{0.608} & \filtermeansd{21.5}{9.12} \\
 & \oraclecell{Oracle} & \oraclecell{\filtermeansd{1.3690}{0.4732}} & \oraclecell{1.000} & \oraclecell{100.0} & \oraclecell{5} & \oraclecell{0.0} \\
\midrule
\multirow{3}{*}{SDXL Base ($5/25$)} & Ours + CRC & \filtermeansd{1.0983}{0.5973} & \filtermeansd{1.349}{0.646} & 93.0 & \filtermeansd{3.446}{0.736} & \filtermeansd{11.1}{14.72} \\
 & Probe-Select + CRC & \filtermeansd{1.0889}{0.6299} & \filtermeansd{1.335}{0.614} & 94.8 & \filtermeansd{3.472}{0.675} & \filtermeansd{10.6}{13.50} \\
 & \oraclecell{Oracle} & \oraclecell{\filtermeansd{1.1723}{0.5667}} & \oraclecell{1.000} & \oraclecell{100.0} & \oraclecell{5} & \oraclecell{0.0} \\
\bottomrule
\end{tabular}
\end{adjustbox}
\end{table*}

\clearpage
\subsection{Additional Visualizations}

\begin{figure*}[p]
    \centering
    \includegraphics[width=\textwidth,height=0.40\textheight,keepaspectratio]
        {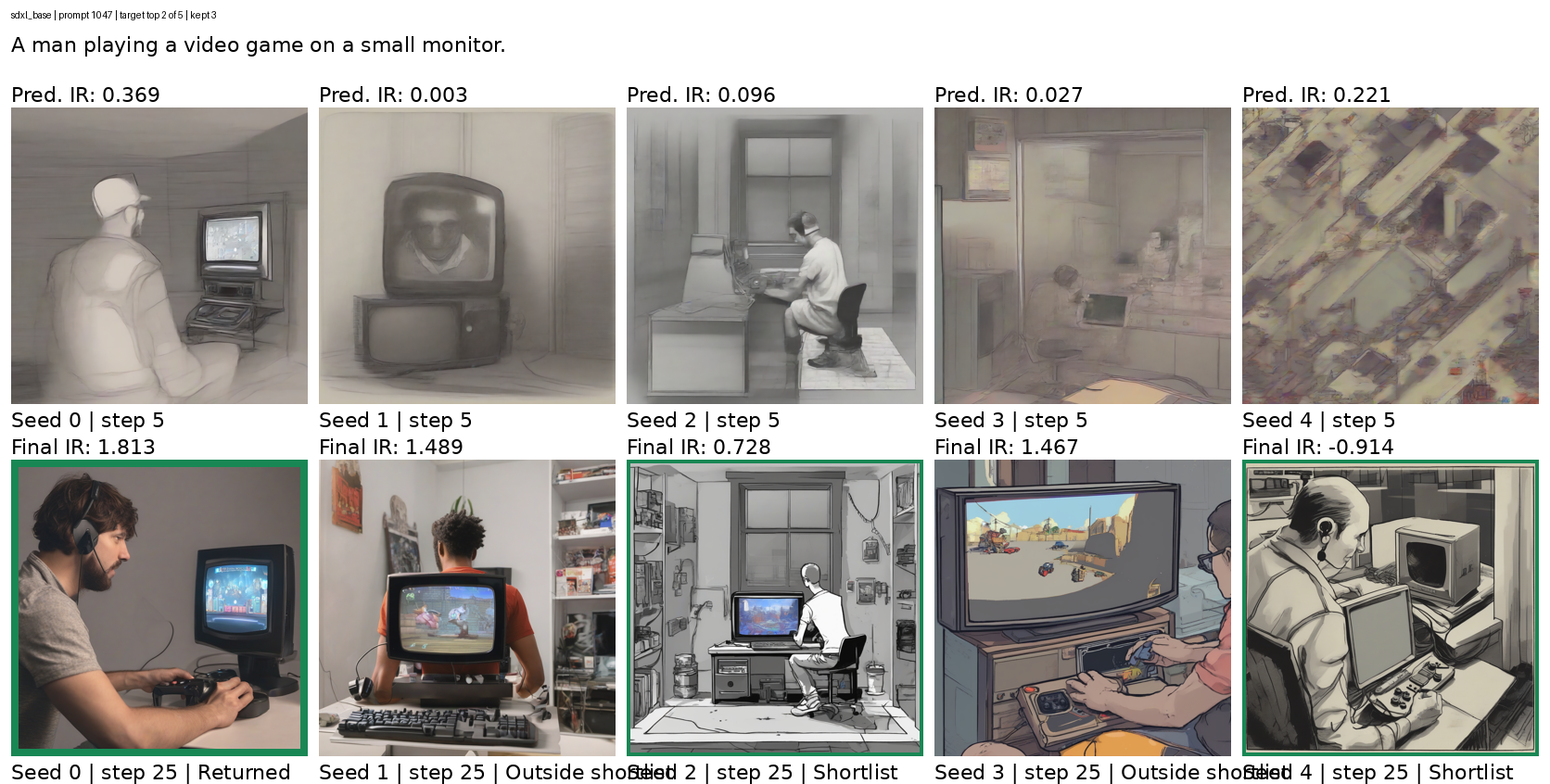}\par\medskip
    \includegraphics[width=\textwidth,height=0.40\textheight,keepaspectratio]
        {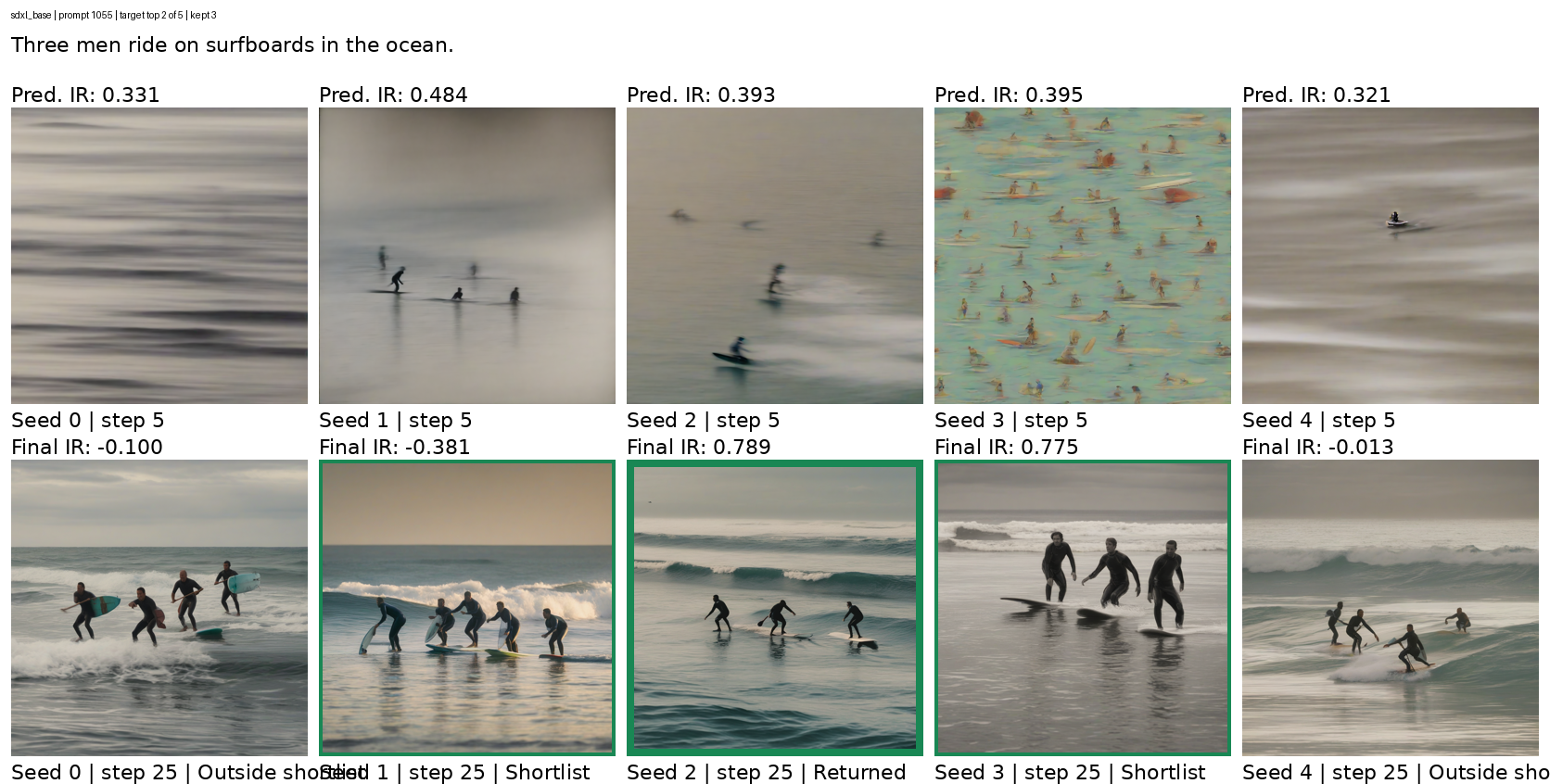}
    \caption{\textbf{CRC selection for SDXL Base.}
    The top and bottom panels show prompts 1047 and 1055, respectively.
    For each prompt, CRC targets inclusion of at least one of the top two
    among five candidates. Predicted final ImageReward appears above each
    step-5 preview, and measured final ImageReward appears above each
    step-25 output. Green outlines mark shortlisted candidates, with a
    thicker outline marking the returned candidate.}
    \label{fig:crc-selection-sdxl}
\end{figure*}

\begin{figure*}[p]
    \centering
    \includegraphics[width=\textwidth,height=0.40\textheight,keepaspectratio]
        {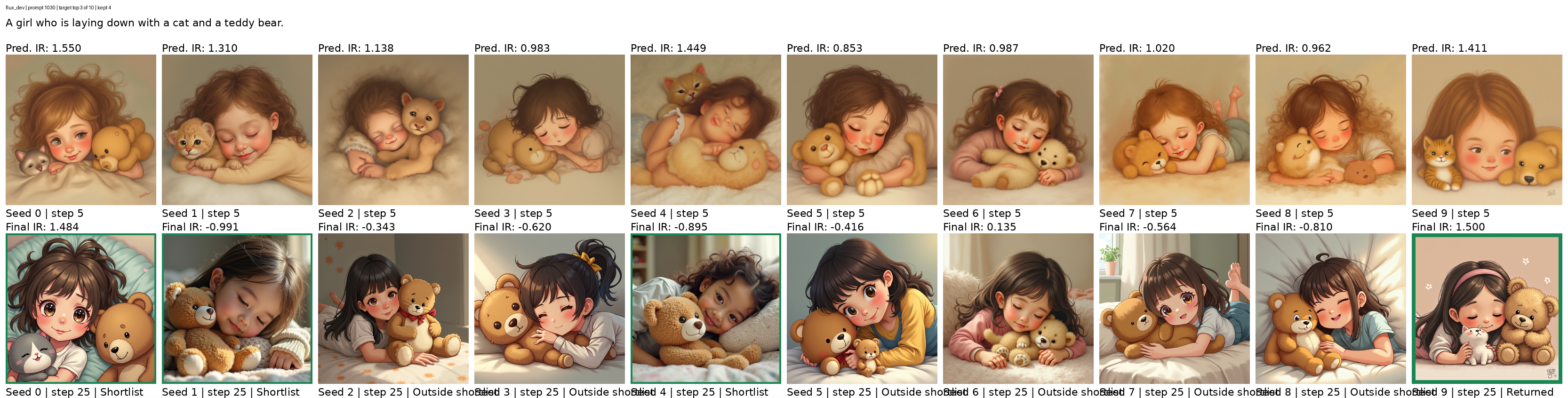}\par\medskip
    \includegraphics[width=\textwidth,height=0.40\textheight,keepaspectratio]
        {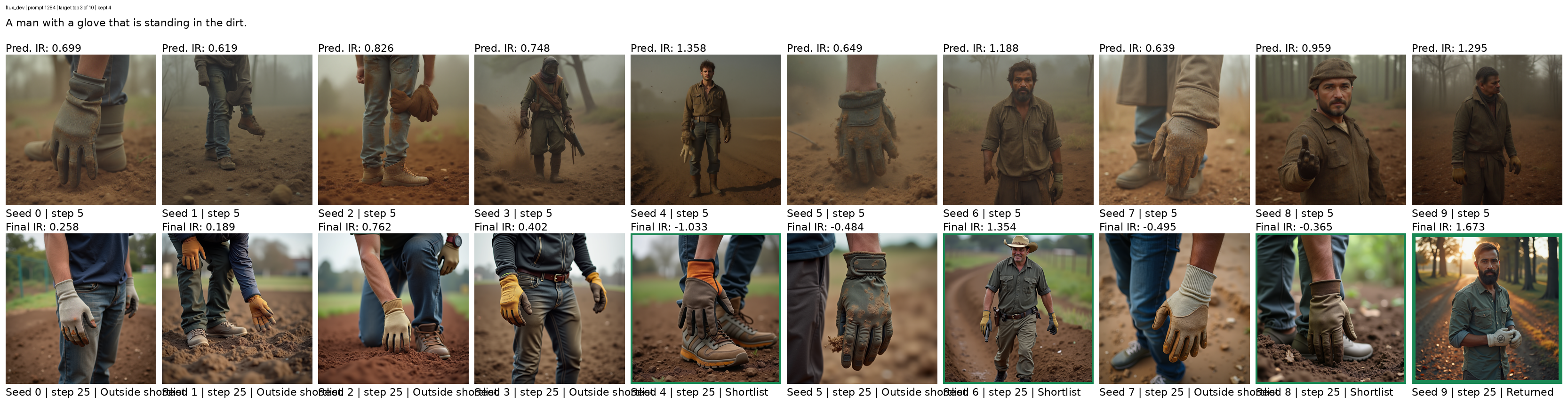}
    \caption{\textbf{CRC selection for FLUX.1-dev.}
    The top and bottom panels show prompts 1030 and 1284, respectively.
    For each prompt, CRC targets inclusion of at least one of the top three
    among ten candidates. Each row shows all ten candidates.
    Predicted final ImageReward appears above each step-5 preview, and
    measured final ImageReward appears above each step-25 output.
    Green outlines mark shortlisted candidates, with a thicker outline
    marking the returned candidate.}
    \label{fig:crc-selection-flux}
\end{figure*}

Figures \ref{fig:crc-selection-sdxl} and \ref{fig:crc-selection-flux} present qualitative examples of the shortlists and the selected seeds for several prompts for SDXL Base and FLUX.1-dev.

\begin{table*}[t]
\centering
\caption{Selection comparison on 1,000 prompts per setting.
Each cell reports success (\%) / denoising steps saved (\%).
Success means returning a true top-3 image among ten candidates
or a true top-2 image among five candidates.
Early-$k$ completes the $k$ highest early-score candidates and
returns their best final image.
IR denotes ImageReward; PS denotes PickScore.}
\label{tab:selection-crc-early}
\small
\setlength{\tabcolsep}{5pt}
\begin{tabular}{llrrrrr}
\toprule
& & \multicolumn{3}{c}{Top-3 of 10}
  & \multicolumn{2}{c}{Top-2 of 5} \\
\cmidrule(lr){3-5}\cmidrule(lr){6-7}
Model & Metric & Ours CRC & Early-2 & Early-3
& Ours CRC & Early-2 \\
\midrule
\multirow{3}{*}{\shortstack[l]{FLUX Dev\\(5--25)}}
 & CLIP & 96.0 / 20.2 & 63.4 / 60.0 & 80.2 / 50.0
        & 96.6 / 8.9 & 77.6 / 40.0 \\
 & IR   & 94.7 / 18.7 & 65.1 / 60.0 & 78.8 / 50.0
        & 93.4 / 12.7 & 76.9 / 40.0 \\
 & PS   & 94.1 / 20.3 & 62.1 / 60.0 & 77.8 / 50.0
        & 93.9 / 11.4 & 76.3 / 40.0 \\
\midrule
\multirow{3}{*}{SDXL Turbo}
 & CLIP & 94.1 / 37.8 & 73.2 / 60.0 & 85.4 / 52.5
        & 95.4 / 25.5 & 84.6 / 45.0 \\
 & IR   & 94.7 / 38.0 & 76.9 / 60.0 & 88.2 / 52.5
        & 93.2 / 31.6 & 85.4 / 45.0 \\
 & PS   & 94.9 / 39.1 & 75.1 / 60.0 & 88.7 / 52.5
        & 95.7 / 27.6 & 83.3 / 45.0 \\
\midrule
\multirow{3}{*}{\shortstack[l]{SDXL Base\\(5--25)}}
 & CLIP & 95.3 / 18.2 & 60.1 / 60.0 & 74.1 / 50.0
        & 94.1 / 11.8 & 72.3 / 40.0 \\
 & IR   & 94.8 / 17.0 & 61.8 / 60.0 & 77.0 / 50.0
        & 93.0 / 11.1 & 74.4 / 40.0 \\
 & PS   & 95.1 / 21.6 & 63.1 / 60.0 & 79.2 / 50.0
        & 94.4 / 10.8 & 73.9 / 40.0 \\
\bottomrule
\end{tabular}
\end{table*}

\section{Early quality prediction without using the quality score of the early image as input}
\label{app:no_early_score}

We replace the ``residual predictor'', which is described in
Section \ref{sec:prediction-experiments_}, with a ``direct predictor'' that estimates the final quality score and its uncertainty from the early-image and prompt embeddings, without receiving the early-image quality score.
For ImageReward, the direct predictor operates on the joint
image--text embedding. For PickScore, it uses the normalized
image and text embeddings, their elementwise product, absolute
difference, and dot product. Both the direct and residual
predictors are trained using identical training and validation
splits. 
Unlike the residual predictor, which predicts a correction to the early score, the direct predictor estimates the final quality score directly.

\paragraph{Comparison between the residual and direct predictors.}
Table~\ref{tab:predictor_ablation} shows that the importance
of the early quality score depends on the underlying metric.
For ImageReward, the direct predictor achieves comparable
performance to the residual predictor, with absolute differences
in Spearman correlation of at most $0.0038$ across all three
generators. For PickScore, the residual predictor consistently
achieves higher correlation and lower RMSE, improving Spearman
correlation by $0.0498$--$0.0714$.

\begin{table}[t]
\centering
\caption{\textbf{Predictors comparison.}
We report Spearman correlation ($\rho$) and RMSE between
predicted and final quality scores across 4,000 held-out prompts,
with one seed per prompt.}
\label{tab:predictor_ablation}
\small
\setlength{\tabcolsep}{3pt}
\begin{tabular*}{\columnwidth}{@{\extracolsep{\fill}}lrrrr@{}}
\toprule
& \multicolumn{2}{c}{Residual}
& \multicolumn{2}{c}{Direct} \\
\cmidrule(lr){2-3}
\cmidrule(lr){4-5}
Generator
& $\rho\,\uparrow$ & RMSE$\downarrow$
& $\rho\,\uparrow$ & RMSE$\downarrow$ \\
\midrule
\multicolumn{5}{@{}l}{\textbf{ImageReward}} \\
\midrule
SDXL Turbo (1/4)
& 0.8117 & 0.4630 & 0.8082 & 0.4684 \\
FLUX Schnell (1/4)
& 0.9433 & 0.2225 & 0.9435 & 0.2248 \\
FLUX Dev (10/50)
& 0.7885 & 0.4375 & 0.7923 & 0.4342 \\
\midrule
\multicolumn{5}{@{}l}{\textbf{PickScore}} \\
\midrule
SDXL Turbo (1/4)
& 0.8750 & 0.5281 & 0.8252 & 0.6227 \\
FLUX Schnell (1/4)
& 0.9548 & 0.3053 & 0.8834 & 0.4991 \\
FLUX Dev (10/50)
& 0.8631 & 0.5575 & 0.8122 & 0.6611 \\
\bottomrule
\end{tabular*}
\end{table}

\paragraph{Filtering across prompts.}
Table~\ref{tab:direct_filtering}
reports the filtering performance of the direct
predictor at a target risk of $20\%$. For ImageReward, the direct predictor achieves
computational savings of $49.0\%$, $39.1\%$, and $33.5\%$ on
FLUX.1-schnell, SDXL-Turbo, and FLUX.1-dev, respectively.
For comparison, the original residual predictor achieves
average savings of $49.75\%$, $37.18\%$, and $33.88\%$,
respectively (cf.~Table \ref{tab:filtering-main_}). For PickScore, the direct predictor
achieves savings of $38.6\%$, $25.1\%$, and $21.1\%$,
respectively.

\begin{table}[h]
\centering
\caption{Direct predictor results at a 20\% target risk. All reported filters passed certification (Clopper–Pearson upper confidence bounds below the target risk of 20\%). ``NFE reduction'' measures the reduction in denoising steps per good image.}
\label{tab:direct_filtering}
\begin{tabular}{llrrr}
\hline
Model & Metric & Bad among kept & NFE reduction (\%) \\
\hline
FLUX Schnell & ImageReward & 10.1\% & 49.0\% \\
FLUX Schnell & PickScore   & 12.0\%  & 38.6\% \\
SDXL Turbo   & ImageReward & 16.3\% & 39.1\% \\
SDXL Turbo   & PickScore   & 15.6\% & 25.1\% \\
FLUX Dev     & ImageReward & 15.5\%  & 33.5\% \\
FLUX Dev     & PickScore   & 12.3\%  & 21.1\% \\
\hline
\end{tabular}
\end{table}

\paragraph{Candidate selection.}
Table~\ref{tab:selection_ablation} presents a similar comparison in
the multiple-seed setting. For ImageReward, removing the explicit
early score has little effect on prediction and selection
performance, with absolute differences in Spearman correlation
of at most $0.0015$ and differences in selection success of at
most $0.5$ percentage points. For PickScore, however, the residual
predictor outperforms the direct predictor across
all three generators in terms of correlation, RMSE, and selection success.

Overall, these results suggest that the joint ImageReward
embedding contains sufficient information to predict the final quality score accurately without explicitly supplying the early score.
For PickScore, incorporating the early score through the
residual formulation provides consistent improvements in both
prediction accuracy and candidate selection.

\begin{table}[h]
\centering
\caption{Predictor comparison for candidate selection.
We report mean within-prompt Spearman correlation (\(\rho\)) across 1,000 prompts with 10 seeds each, and RMSE across all 10,000 prompt–seed pairs.
Success denotes the percentage of prompts for
which the selected candidate achieves the highest final score
among all ten candidates. Completed denotes the number of
candidates completed per prompt. Steps saved are measured
relative to completing all ten candidates.}
\label{tab:selection_ablation}
\small
\setlength{\tabcolsep}{4pt}
\begin{tabular*}{\textwidth}{@{\extracolsep{\fill}}llrrrrr@{}}
\toprule
Generator & Predictor & $\rho\,\uparrow$ & RMSE$\downarrow$
& Success (\%) & Completed & Steps saved (\%) \\
\midrule
\multicolumn{7}{@{}l}{\textbf{Top-one selection out of ten
--- ImageReward}} \\
\midrule
\multirow{2}{*}{SDXL Turbo (1/4)}
& Residual   & 0.8173 & 0.4696 & 22.2 & 1 & 67.5 \\
& Direct & 0.8158 & 0.4762 & 22.7 & 1 & 67.5 \\
\midrule
\multirow{2}{*}{FLUX Schnell (1/4)}
& Residual   & 0.9508 & 0.2157 & 53.2 & 1 & 67.5 \\
& Direct & 0.9506 & 0.2173 & 53.5 & 1 & 67.5 \\
\midrule
\multirow{2}{*}{FLUX Dev (5/25)}
& Residual   & 0.7209 & 0.4919 & 16.5 & 1 & 70.0 \\
& Direct & 0.7219 & 0.4938 & 16.5 & 1 & 70.0 \\
\midrule
\multicolumn{7}{@{}l}{\textbf{Top-one selection out of ten
--- PickScore}} \\
\midrule
\multirow{2}{*}{SDXL Turbo (1/4)}
& Residual   & 0.8820 & 0.5120 & 23.2 & 1 & 67.5 \\
& Direct & 0.8296 & 0.6144 & 20.0 & 1 & 67.5 \\
\midrule
\multirow{2}{*}{FLUX Schnell (1/4)}
& Residual   & 0.9578 & 0.3042 & 50.4 & 1 & 67.5 \\
& Direct & 0.8949 & 0.4927 & 43.7 & 1 & 67.5 \\
\midrule
\multirow{2}{*}{FLUX Dev (5/25)}
& Residual   & 0.8280 & 0.6293 & 13.5 & 1 & 70.0 \\
& Direct & 0.7927 & 0.6991 & 12.9 & 1 & 70.0 \\
\bottomrule
\end{tabular*}
\end{table}

\newpage
\end{document}

%% file: preamble.tex
\usepackage{multirow}
\newcommand{\oraclecell}[1]{\textcolor{black!60}{#1}}
\usepackage{placeins}
\usepackage{adjustbox}
\usepackage{adjustbox}
\usepackage{booktabs}
\usepackage{multirow}
\usepackage{xcolor}
\usepackage{float}
\usepackage{tikz}
\usetikzlibrary{arrows.meta,positioning}
\usepackage{booktabs,adjustbox,multirow,xcolor}